\documentclass[twocol]{ametsocV6.1}

\usepackage{tabularx}
\usepackage{url}
\usepackage[inline]{trackchanges}
\usepackage{soul}
\usepackage{booktabs}
\usepackage{amsmath}
\usepackage{hyperref}
\usepackage{booktabs}
\usepackage{svg}
\usepackage{longtable}
\usepackage{booktabs}
\usepackage{graphicx}
\usepackage{tabularx}
\usepackage{placeins}
\usepackage{needspace} %

\title{Product Error Networks: A Deep Learning Framework for Probabilistic Bias Correction of Radar Rainfall Errors across CONUS}

\authors{Levi Harris\aff{a}\correspondingauthor{Levi Harris, harris.le@northeastern.edu}, Danish Mansoor\aff{a}, Auroop Ganguly\aff{a}\correspondingauthor{Auroop Ganguly,\hfil\break a.ganguly@northeastern.edu}}
\affiliation{\aff{a}{Sustainability and Data Sciences Laboratory, Civil and Environmental Engineering, Northeastern University, Boston, MA, USA}}

\abstract{Ground radar networks supply near-real-time precipitation observations over large areas, providing essential decision support to transportation managers, aviators, hydrologists, and meteorologists across the contiguous United States (CONUS). For practical reasons, raw radar observations are processed into gridded datasets that enable additional applications to hydrologic modeling, water balance studies, and forecast validation. However, these products are known to degrade substantially in regions with coverage gaps and complex mountainous terrain—including large swaths of California and the Pacific Northwest. While machine learning methods have been proposed for deterministic bias correction, prior studies have been limited to regional or local scales and focus on daily rather than hourly precipitation. In practice, stakeholders need hourly estimates of both product bias and uncertainty across the U.S. to make informed decisions and support probabilistic modeling applications. To address this gap, we propose a deep learning framework that generates probabilistic bias corrections of the Multi-Radar Multi-Sensor (MRMS) radar QPE across CONUS at hourly-to-daily timescales. Our proposed product error networks (PENs) learn to correct diverse and event-specific error sources (overshooting, beam blockage, radar outages) by mapping from auxiliary variables to surface observations. Evaluated during 2025 (a full year of test data), our method enhances both deterministic and probabilistic MRMS skill in the West—reducing hourly mean absolute error by 23.2\% while improving probability score by 21.4\% compared to established probabilistic models. Our results demonstrate that product error networks enhance the real-world utility of gridded radar rainfall products by correcting systematic biases and generating high-resolution uncertainty estimates, information which is currently unavailable in operations.}

\begin{document}
\maketitle
\lhead{\color{gray}Generated using the official AMS \LaTeX\ template v6.1 two-column layout.}

\statement
For decades, weather forecasters across the United States have relied on ground radars to observe and predict hazards ranging from tornadoes to giant hail and flash flooding. Here we show that between 2021 and 2026, gridded radar rainfall estimates performed worse in the western United States when validated against gauge accumulations. During this period, large coverage gaps and complex terrain contributed to rainfall underestimation in regions like California and the Colorado River Basin. We go on to develop a machine learning framework that corrects these errors in real time while simultaneously providing critical uncertainty information to decision-makers. These results carry importance for warning issuance, weather and flood modeling, and climate studies—domains that each rely on radar rainfall products.

\section{Introduction}

For decades, weather radar networks spanning the contiguous United States (CONUS) have enabled real-time, high-resolution detection of storm-related hazards, including tornadoes, flash floods, and hail \citep{battan1973radar, brandes1979radar, Doviak1984, Crum1993}. Importantly for hydrologists, these instruments are used to create maps of quantitative precipitation estimates (QPEs) that close the gaps between sparse rain gauge networks \citep{Zawadzki1982, Zhang2011, Zhang2016}. However, weather radar performance is known to degrade in regions characterized by complex mountainous terrain, or in areas denied access to an adjacent radar; these errors typically present as systematic underestimations of area total rainfall \citep{Maddox2002, Lee2006, Villarini2010, Krajewski2010}. Thereafter \textit{systematic biases} in rainfall estimates can cascade, producing errors in early warning systems \citep{Cho2020}, precipitation forecasts \citep{Wilson2020}, hydrological models \citep{Rossa2010, He2011}, and climate studies \citep{Eldardiry2015}. Beyond biases, \textit{random errors} are prevalent in radar rainfall estimates originating from instrumentation noise, variability in precipitation processes, or uncertainty inherent in the spatial or temporal scales of analysis \citep{Bras1993}. Consequently, probabilistic models capable of generating full distributions of QPE errors at multiple scales are highly desirable in a variety of operational contexts.

Statistical radar error models (REMs) attempt to characterize the relationship between true surface precipitation accumulation and radar QPEs, optionally conditioned on auxiliary variables. Several REMs have been developed for weather radars comprising the Next Generation Weather Radar (NEXRAD) network using gauge accumulations as ground truth \citep{Glitto1997, Ciach2007, Krajewski2011, Grams2014, Villarini2014, Martinaitis2018, Ciach2020}. While gauges are prone to undercatch, reporting delays, random errors, and grid-point representativeness issues, they are widely regarded as more representative of true surface accumulations than radar QPEs when averaging over longer time intervals, multiple co-incident gauges, and smaller areas \citep{Kitchen1992, Ciach1999b, Ciach2003, Habib2004, Villarini2008, Ochoa-Rodriguez2019-kx}. Large volumes of gauge data have enabled quantitative estimates of multiplicative bias correction factors for different storm types, seasons, radar distance regimes, and other conditions \citep{Glitto1997, Ciach2007, Krajewski2011}. However, as alluded to above, uncertainties remain after correcting for systematic biases. Consequently, several studies have proposed parametric and non-parametric probabilistic models of radar rainfall error at the native product grid scale \citep{Kitchen1992, Ciach1999, Ciach2003, Habib2004, Villarini2008, Villarini2009-ii, Villarini2014, Kirstetter2015}. Application of these methods has enabled the creation of probabilistic QPE (PQPE) fields, which, unlike deterministic QPEs, unlock applications for probabilistic streamflow and flood modeling \citep{Germann2009}. Despite these efforts, characterization of the spatial and temporal dependencies of the QPE error structure at fine scales remains a distant goal, in part due to its dependence on numerous interacting variables and spatial and temporal features which are ill-suited for classical statistical models \citep{Kirstetter2015}. Until now, this gap has in part precluded deployment of PQPEs into operational gridded radar rainfall systems.

Over the past decade, the National Severe Storms Laboratory (NSSL) in Norman, Oklahoma, has developed the rapidly updating Multi-Radar Multi-Sensor (MRMS) dataset \citep{Zhang2011, Zhang2016}, which provides seamless, quality-controlled QPEs over CONUS derived from the Weather Surveillance Radar-1988 Doppler (WSR-88D) radar network. As of writing, MRMS utilizes a weighted blend of single- and dual-polarization precipitation retrievals \citep{Ryzhkov1995, Ryzhkov2014, Zhang2020, Ryzhkov2022} layered together with other data processing algorithms \citep{Martinaitis2018} to generate surface precipitation rate and accumulation maps on a \(0.01^{\circ} \times 0.01{^\circ}\) grid every two minutes. Today, MRMS is a foundational resource in operational hydrometeorology—providing guidance to National Weather Service (NWS) forecast offices and River Forecast Centers (RFCs), while forcing atmospheric and hydrologic models \citep{Gourley2017, Dowell2022} and serving as ground truth for applications like precipitation nowcasting \citep{sonderby2020metnet, espeholt2022deep, andrychowicz2023deep}. However, MRMS QPEs are currently deterministic, despite known uncertainties stemming from variations in the vertical profile of reflectivity (VPR), beam blockage in complex mountainous terrain, overshooting of shallow precipitation processes, errors enhanced by sub-cloud evaporation, and large radar coverage gaps affecting regions like the Pacific Northwest \citep{Martinaitis2020, hanft2023}. While persistent biases (e.g., regional) are easily corrected, biases at the event scale are both unique and complex. 

In response to the challenge of modeling the spatial and temporal factors controlling MRMS QPE errors, recent studies have evaluated machine learning (ML) techniques leveraging auxiliary variables paired with large datasets of surface observations \citep{Osborne2023, White2024, Osborne2026}. One attractive property of machine learning models is an ability to learn hierarchical representations from data while extending gracefully to high-dimensional spatial and temporal inputs \citep{Murphy2012, Goodfellow2016}. While these studies showcase the promise of ML for QPE error modeling, they remain restricted to regional domains (e.g., California, portions of the Rocky Mountains) and fail to model full conditional distributions of radar rainfall errors. These limitations leave MRMS users across CONUS without probabilistic guidance required for decision-making under uncertainty and probabilistic hydrological workflows (e.g., flash flood forecasting) \citep{Gourley2017}.

Addressing these gaps requires an up-to-date, quantitative assessment of MRMS QPE skill, as well as a scalable, low-latency framework capable of capturing complex, fine-scale error dependencies. Consequently, the main contributions of this study are twofold: (1) a continental-scale evaluation of MRMS QPE skill during the 2020s, and (2) a deep learning framework for probabilistic bias correction of MRMS QPE error at hourly resolution across CONUS. We expand on these contributions below.

\begin{itemize}
    \item Examining over 16,500 quality-controlled, hourly rain gauges across CONUS from January 2021 to September 2026, we find evidence for persistent dry biases in the MRMS Radar Only QPE west of 100\(^{\circ}\)W, especially in radar coverage gaps and areas of complex mountainous terrain. In contrast, the radar-based QPE was virtually unbiased nationwide and slightly overestimated rainfall east of 100\(^{\circ}\)W. During our study period, underestimation of heavy rainfall at sub-daily to daily scales occurred frequently during the cool season along the West Coast, coinciding with shallow and orographically enhanced stratiform rainfall, even where radar coverage was generally good. Moreover, we observe that event total underestimation oftentimes resulted from, or was exacerbated by, transient instrumentation issues (e.g., radar outages).
    \item We propose product error networks (\textbf{PENs}): a probabilistic REM framework that factorizes errors into deterministic and random components, each parameterized by a separate neural network. PENs are trained end-to-end to predict the posterior distribution of QPE errors conditioned on spatial, temporal, geographic, radar, weather model, and additional auxiliary features. Using our task formulation, we can apply probabilistic bias corrections at hourly-to-daily time scales to QPE grids, at once reducing predictable biases while characterizing the inherent uncertainty associated with area-averaged rainfall estimation. 
    \item Later, we report on an intercomparison of PENs and previous state-of-the-art probabilistic methods using a large test set of novel rainfall events. PENs generalize remarkably well to events several years beyond their training data and when evaluated at thousands of held-out gauge sites. Crucially, our approach ameliorates significant underestimation biases in the Pacific Northwest, California, and Upper Colorado River basins—as well as broad stretches of the West Coast. Moreover, across CONUS, our model achieves improvements in mean absolute error (MAE) and continuous ranked probability score (CRPS) of 23.0\% and 20.1\% for hourly rainfall compared to MRMS and the next best probabilistic baseline, respectively. 
\end{itemize}

The rest of our paper is structured as follows. In Section 2, we describe our dataset collection and quality-control procedures and the product error network method. Section 3 provides PEN implementation details and outlines our evaluation metrics; we also overview MRMS QPE skill over CONUS from 2021 to 2026 and compare PENs to existing REMs across CONUS and three case studies. We summarize our findings and discuss the limitations of our approach in Section 4. Implementation details for all baseline methods are provided in Appendix B.

\section{Methods}

\subsection{Multi-source dataset and sample construction}

We develop and evaluate REMs using a multi-source dataset of rain gauge, radar, numerical weather prediction (NWP), and auxiliary features available over CONUS from January 2021 to September 2026 (Table \ref{tab:features}). Our purpose in compiling these data is to characterize both the quality of radar observations during a rainfall event (e.g., distance from target, scanning height) and the true hourly total rainfall over a grid area. By including spatiotemporal features in our analysis and features related to precipitation regime, we also aim to model factors known to control the variability of precipitation processes, and thereby random errors in radar QPEs \citep[e.g.,][]{White2024}.

\begin{table*}[!tbp]
\centering
\footnotesize
\renewcommand{\arraystretch}{1.044}
\begin{tabularx}{\textwidth}{@{}l*{4}{>{\centering\arraybackslash}X}@{}}
\topline
 & \multicolumn{2}{c}{3 h, 6 h, 24 h} & \multicolumn{2}{c}{1 h} \\
\cmidrule(lr){2-3}\cmidrule(l){4-5}
 & \(\hat{h}\) & \(\hat{e}\) & \(\hat{h}\) & \(\hat{e}\) \\
\midline
\textbf{MRMS} & & & & \\
\quad Reflectivity at 0$^\circ$C\(^*\) & \checkmark & \checkmark & \checkmark & \checkmark \\
\quad Reflectivity at $-5$, $-10$, $-15$, and $-20^\circ$C\(^*\) & \checkmark & \checkmark & & \\
\quad Reflectivity lapse, 0 to $-10^\circ$C\(^*\) & & & \checkmark & \checkmark \\
\quad Seamless hybrid scan reflectivity height (SHSRH)\(^*\) & \checkmark & \checkmark & & \\
\quad SHSRH relative to HRRR 0$^\circ$C height\(^*\) & & & \checkmark & \checkmark \\
\quad Bright-band bottom height\(^*\) & \checkmark & \checkmark & & \\
\quad Bright-band top height\(^*\) & \checkmark & \checkmark & \checkmark & \checkmark \\
\quad Radar accumulation quality index (RQI) & \checkmark & \checkmark & \checkmark & \checkmark \\
\quad Surface precipitation type & \checkmark & \checkmark & \checkmark & \checkmark \\
\quad Synthetic precipitation rate ID & \checkmark & \checkmark & \checkmark & \checkmark \\
\quad Radar-only 15-min QPE neighborhoods (1, 3, 9 km)\(^\ddagger\) & & & \checkmark & \checkmark \\
\quad Radar-only 1-h QPE & \checkmark & \checkmark & \checkmark & \checkmark \\
\addlinespace[2pt]
\textbf{HRRR} & & & & \\
\quad LCL height & \checkmark & \checkmark & \checkmark & \checkmark \\
\quad 2-m relative humidity & \checkmark & \checkmark & & \\
\quad 10-m $u$- and $v$-wind components & \checkmark & \checkmark & & \\
\quad 1-h QPF & \checkmark & \checkmark & & \\
\quad 1-h QPF neighborhoods (3, 9 km)\(^\ddagger\) & & & \checkmark & \checkmark \\
\quad 0$^\circ$C height & & & \checkmark & \checkmark \\
\quad 2-m temperature & & & \checkmark & \checkmark \\
\quad Precipitable water & & & \checkmark & \checkmark \\
\quad Most-unstable CAPE & & & \checkmark & \checkmark \\
\quad 0--6-km storm motion ($u$, $v$) & & & \checkmark & \checkmark \\
\addlinespace[2pt]
\textbf{Miscellaneous} & & & & \\
\quad Latitude and longitude & \checkmark & \checkmark & \checkmark & \checkmark \\
\quad Gauge elevation and HRRR terrain height & \checkmark & \checkmark & \checkmark & \checkmark \\
\quad Distance to nearest WSR-88D & \checkmark & \checkmark & \checkmark & \checkmark \\
\quad Distance to second-nearest WSR-88D & & & \checkmark & \checkmark \\
\quad Elevation of nearest WSR-88D & & & \checkmark & \checkmark \\
\quad Lowest 0.5$^\circ$ beam height& & & \checkmark & \checkmark \\
\quad Season flag (warm/cool) & \checkmark & \checkmark & \checkmark & \checkmark \\
\quad Hour (UTC) & \checkmark & \checkmark & \checkmark & \checkmark \\
\quad Day of year & \checkmark & \checkmark & \checkmark & \checkmark \\
\botline
\end{tabularx}
\caption{Input features to conditional bias (\(\hat{h}\)) and random error (\(\hat{e}\)) networks for multi-hour and hourly model variants. \(^*\)From 30 intra-hour fields per hour, derive min., max., median, std., and count. \(^\ddagger\)Spatial crops contain \(15 \times 15\) grid cells centered about a central pixel. Radar QPE patches are taken for six consecutive 15-min timesteps; HRRR QPF patches are taken from the current and previous hourly model cycles (Appendix A).}
\label{tab:features}
\end{table*}

Here we gathered hourly rain gauge accumulations from the NCEI Global Historical Climatology Network hourly dataset \citep[GHCNh;][]{Menne2023GHCNh} as well as the ASOS/AWOS and HADS networks archived on the Iowa Environmental Mesonet \citep[IEM;][]{IEM2026}. Duplicate gauges and hourly samples with missing data were discarded. Next, gauge observations were temporally aligned to obtain hourly accumulations (\(G\); mm). For each retained gauge-hour, we fetched MRMS Radar Only 1-h QPE (\(R^{*}\); mm) fields along with other MRMS variables—such as isothermal reflectivity, precipitation type, and retrieval type—that are used by MRMS to derive rain rates. A similar procedure was utilized to align High-Resolution Rapid Refresh (HRRR) NWP model fields to gauge reports \citep{Dowell2022}. The HRRR supplies valuable context regarding each storm's environment and evolution, along with supplemental estimates of rainfall based on bulk parameterizations. Inclusion of these quantitative precipitation forecasts (QPFs) has improved QPE skill in prior studies of ML for precipitation estimation \citep{Osborne2026}. Finally, several auxiliary spatial and temporal variables (e.g., latitude/longitude, gauge elevation, season) were added to capture regional, seasonal, and orographically-enhanced fluctuations in QPE bias. 

Several quality control (QC) filters were applied to remove faulty gauges and reduce other confounding sources of error. We rejected gauges with source-flagged observations, implausible accumulations or reporting problems. We also removed hours for which \(R^{*}<0.1\) mm or \(G<0.1\) mm (i.e., dry hours) as well as hours containing snow or hail (as indicated by the intra-hour MRMS \texttt{PrecipFlag}). In agreement with past studies from the MRMS team, we find that removing dry hours helps eliminate frozen (non-reporting) gauges while reducing variance in our analysis \citep{Cocks2016, Cocks2017}. Unfortunately, both radar and gauge observations decline in quality for measurements of solid precipitation. As the radar beam intersects the melting layer, a so-called ``bright band'' effect occurs associated with artificial spikes in reflectivity \citep{battan1973radar}. Moreover, gauge measurements of solid precipitation are both less common (requiring specialized hardware) and suffer from undercatch \citep{WMO2024Vol1}. Nonetheless, we retain over 19M hourly wet samples after the application of these strict filtering criteria. (Further details on the design and preparation of our multi-source dataset may be found in Appendix A). An expanded study of MRMS skill for liquid \textit{and} solid precipitation is an excellent avenue for future research.

\subsection{Product error networks}

The MRMS Radar Only QPE (``MRMS'' herein) is a deterministic estimator of surface precipitation accumulations defined over a \(0.01^{\circ}\ \times 0.01^{\circ}\) area \((A)\) and time interval \((T)\). These estimates may deviate from gauge accumulation measured for the same \(T\) at a point located inside the area \(A\). It is generally assumed that for longer temporal accumulations, higher rainfall intensities, and when considering a large number of samples and gauges, values of \(G\) are better representations than radar estimates of the true but unknown, area-averaged rainfall. Therefore, better agreement between radar QPEs and rain gauge accumulations is desirable. These assumptions motivate us to consider radar rainfall errors relative to gauge accumulations for the remainder of this study.

As in \cite{Ciach2007}, we partition QPE errors into functions whose product-terms separate the systematic and random components of error. This approach yields modular, interpretable models that can be re-configured to deterministic or probabilistic workflows (e.g., different hydrologic modeling frameworks) without the need for model recalibration. We begin by computing and applying a systematic bias factor using samples from a training set population
\begin{equation}
    b_0 = \frac{\sum_i G_{i}}{\sum_i R^{*}_i}, \quad R = b_0 R^{*}.
    \label{eq:bias-removal}
\end{equation}
Next, we can express gauge accumulations as the product of a deterministic function (\(h\))—giving the expected bias conditioned on \(R\) and a vector of auxiliary variables (\(\mathbf{X}\)) (elevation, dewpoint, QPF, etc.)—and a random error term (\(e\)):
\begin{align}
    h(R, \mathbf{X}) = E[G \mid R, \mathbf{X}] \\ 
    G   = h(R, \mathbf{X})e(R, \mathbf{X})
    \label{eq:product-error}
\end{align}
However, gauge accumulations are often delayed or unknown in an operational setting. Consequently we approximate the error components in Eq. \eqref{eq:product-error} as the separate learnable functions
\begin{align}
    \hat{h}(R, \mathbf{X}; \theta) = E[\hat{G} \mid R, \mathbf{X}] \text{, and }\\
    \hat{e} \sim \hat{p} (G/\hat{h} \mid R, \mathbf{X}; \phi),
    \label{eq:multi-decomp}
\end{align}
allowing us to model the full conditional distribution of predicted gauge accumulations (\(\hat{G}\); mm) simply as
\begin{equation}
    \hat{G} \sim \hat{h}\hat{e}.
    \label{eq:pen}
\end{equation}

Breaking with past works, we choose to implement the functional error-components as deep neural networks. Within a deep learning (DL) paradigm, representations of input features are learned sequentially in the layers of a neural network with the goal of generating new features that help predict a target label \citep{Goodfellow2016}. DL models also inherit the advantages of ML models, namely the ability to capture complex, non-linear, relationships while scaling gracefully to large training datasets and multivariate inputs \citep{Murphy2012}. Here the term \(\hat{h}\) is modeled as a plain multilayer perceptron (MLP) and \(\hat{e}\) as a Convolutional Neural Network (CNN) \citep{LeCun1998}. CNNs enjoy the additional benefit of including inductive biases for spatial inputs. We find that when predicting the random error term, the inclusion of spatial context boosts model performance; however, CNNs fail to outperform a simple MLP when predicting \(\hat{h}\).

Once trained, product error networks generate fast, skillful estimates of the full conditional distribution of QPE errors. As we demonstrate later on, calculating statistics on these distributions opens up several useful applications to the MRMS QPE.

\section{Experiments}

\subsection{PEN model implementation and training protocols}

To accommodate MRMS users working across a range of timescales, we train both hourly and temporally accumulated variants of PENs. Our study primarily concerns hourly precipitation given that gauge accumulations are usually available after 60 minutes of latency. However, bias corrections for radar QPEs are still required at longer accumulations, especially wherever surface observations are sparse. For all model variants, we implement the bias component \(\hat{h}\) as a three-layer MLP with interleaved SiLU activation functions \citep{Elfwing2017} and dropout \citep{Srivastava2014} applied to each layer, where the final network output is a single neuron with a softplus activation. In contrast, for the hourly variant only, \(\hat{e}\) is implemented as a CNN with three convolutional layers and an output dimension of 128. For all models discussed here, the \( \hat{h} \) network is trained to minimize an MSE loss function
\begin{equation}
    \mathcal{L}_{h} = \frac{1}{n} \sum_i ( G_i - \hat{h}_i )^2,
\end{equation}
whereas the model parameterizing \(\hat{e}\) learns to minimize the negative log likelihood over a \(k\)-bin empirical distribution
\begin{equation}
    \mathcal{L}_{e} = -\sum_i \log P[e_{i,k} \mid R, \mathbf{X}] .
\end{equation}

Our multi-source dataset is partitioned into training, validation, and test sets using samples from the years 2021-2023, 2024, and 2025-2026, respectively. For all models discussed here, model parameters are calibrated using samples from the training set, while samples from the validation set are used to evaluate hyperparameter choices and out-of-distribution generalization; evaluations on the test set were run once. We trained four separate PENs corresponding to accumulation windows of 1, 3, 6, and 24 hours. Training took approximately 25 minutes for the multi-hour PEN models on an NVIDIA H200 GPU, while the hourly model required roughly 3 hours of training time on an NVIDIA A100 GPU.

\begin{figure*}[tbp]
    \centering
    \includegraphics[width=0.9894\linewidth]{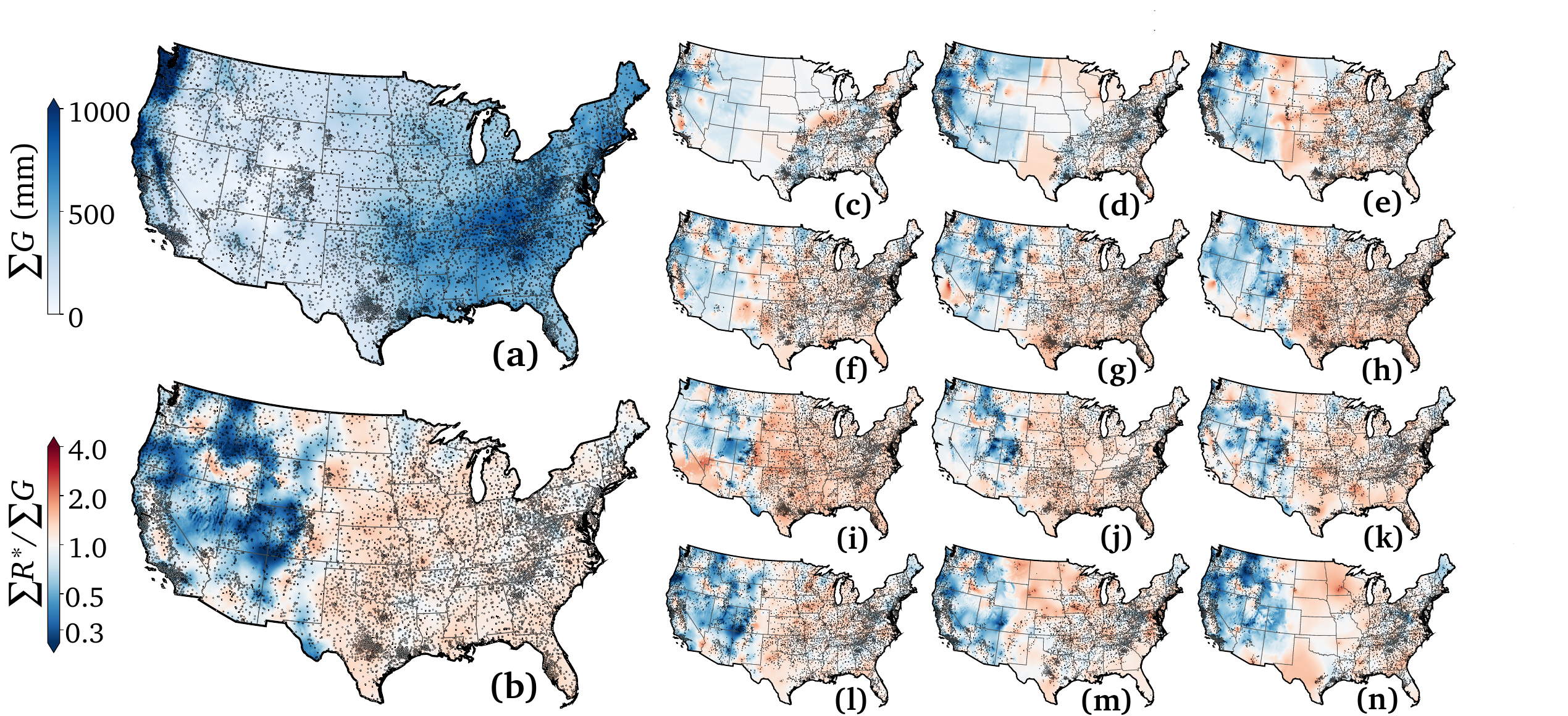}
    \caption{\textbf{(a)} Total annual gauge accumulation over the contiguous United States computed from hourly wet samples during 2025; results for P2-P98 gauge accumulations shown. Gauges recording at least 10 wet samples shown in each map. A smooth, interpolated colorfill is added to the map background for visualization purposes; validation only performed against gauge
     networks. \textbf{(b)} Annual MRMS mean bias ratio calculated as the ratio of total MRMS Radar Only QPE to total gauge accumulation. \textbf{(c-n)} MRMS monthly mean bias ratio for January-December, 2025, respectively.}
    \label{fig:mrms_conus_mean_bias}
\end{figure*}

\subsection{QPE skill metrics}

To evaluate the skill of the MRMS QPE against gauge accumulations and assess our probabilistic error modeling framework, we employ several deterministic and probabilistic metrics common in the literature. For instance, the mean bias ratio (MBR) summarizes the overall bias of an estimator's predictions \((\hat{G})\) relative to gauge accumulations over a population of samples:
\begin{equation}
    \text{MBR} = \frac{\sum_i \hat{G}_i}{\sum_i G_i}.
\end{equation}
Moreover, the MAE, MSE, and root mean squared error (RMSE) measure the magnitude of an estimator's errors relative to gauge accumulations
\begin{align}
    \text{MAE} = \frac{1}{n} \sum_i | G_i - \hat{G_i} |, \\ 
    \text{MSE} = \frac{1}{n} \sum_i (G_i - \hat{G_i})^2, \text{ and} \\
    \text{RMSE} = \left[ \frac{1}{n} \sum_i (G_i - \hat{G_i})^2 \right]^{1/2},
\end{align}
while correlation coefficient (CC) measures the strength of the linear relationship between \(\hat{G}\) and \(G\):
\begin{equation}
    \text{CC} =  \frac{\sum_i(\hat{G}_i - \hat{G}_{m})(G_i - G_{m})}{\left[\sum_i(\hat{G}_i - \hat{G}_{m})^2
    \sum_i(G_i - G_{m})^2\right]^{1/2}},
\end{equation}
where the subscript \(m\) denotes the mean over the evaluation samples. To evaluate how well an estimator detects gauge accumulations above a given threshold, we also report the probability of detection (POD), false alarm ratio (FAR), and critical success index (CSI). For a given threshold \(t\), we count sample \(i\) as a true positive (TP) if both \(G_i \ge t\) and \(\hat{G}_i \ge t\), a false negative (FN) if \(G_i \ge t\) and \(\hat{G}_i < t\), and a false positive (FP) if \(G_i < t\) and \(\hat{G}_i \ge t\); these metrics are given as
\begin{align}
    \text{POD} = \frac{\text{TP}}{\text{TP} + \text{FN}}, \\
    \text{FAR} = \frac{\text{FP}}{\text{TP} + \text{FP}}, \text{ and} \\
    \text{CSI} = \frac{\text{TP}}{\text{TP} + \text{FN} + \text{FP}}.
\end{align} The metrics above summarize distinct aspects of a point estimator's performance; however, product error networks predict a full conditional distribution of gauge accumulations, and probabilistic metrics are therefore appropriate. Consequently, here, we report the continuous ranked probability score (CRPS), a strictly proper scoring rule commonly used to evaluate ensemble weather forecasts \citep{Gneiting2007}:
\begin{equation}
    \text{CRPS}(\hat{F}_{G}, G) =
\int_{-\infty}^{\infty}
[ \hat{F}_{G}(x) - H(x - G) ]^2 dx,
\end{equation}
where \(\hat{F}_{G}\) is the predictive cumulative distribution function and \(H\) denotes the Heaviside step function. Together, these metrics summarize the bias, error magnitude, linear association, and probabilistic accuracy of precipitation estimators relative to gauge accumulations.

\begin{figure*}[tbp]
    \centering
    \includegraphics[width=0.9656\linewidth]{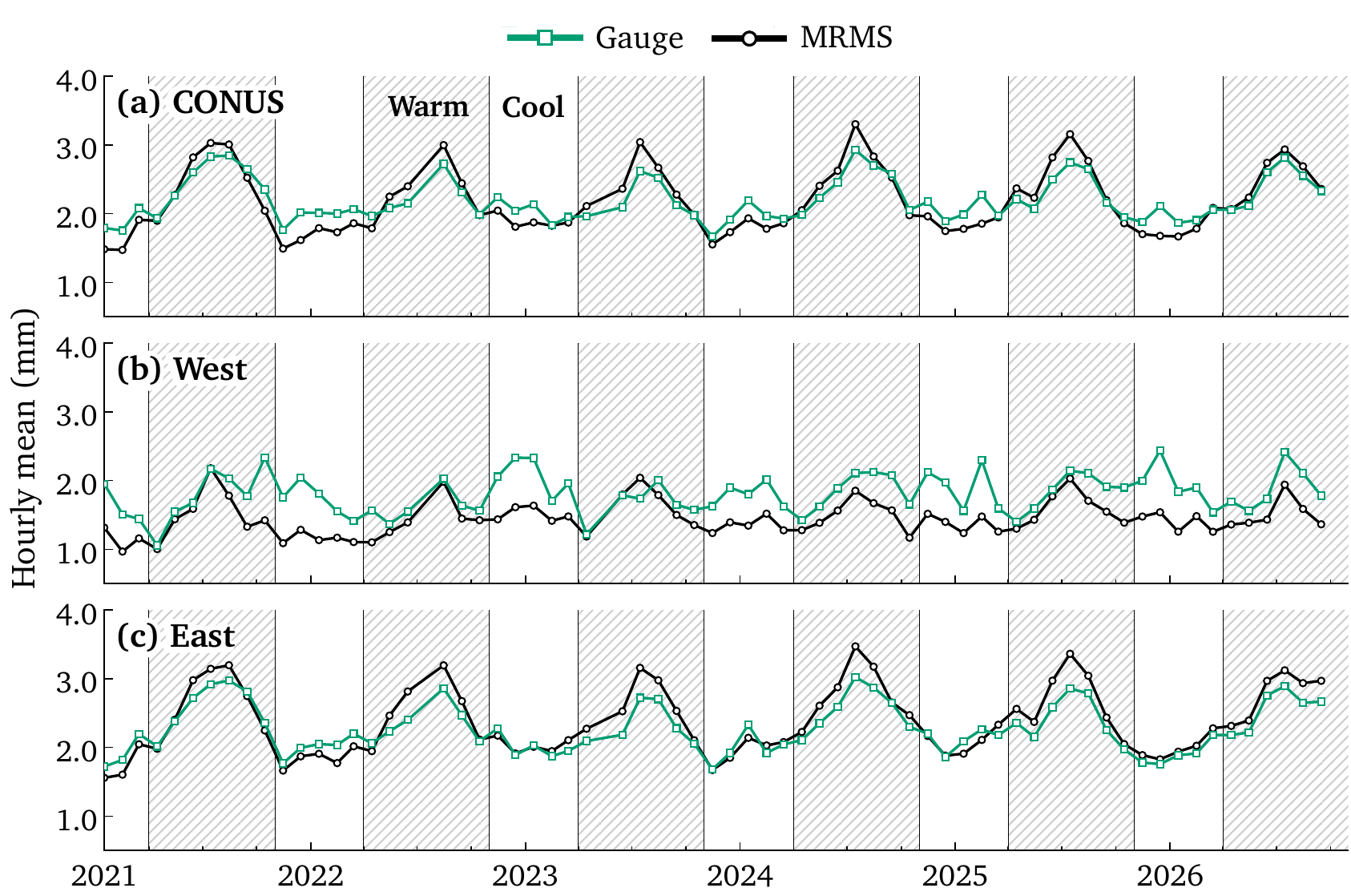}
    \caption{Monthly all sample mean of hourly rainfall measured by the MRMS Radar Only QPE (black) and colocated rain gauges (green); warm (cool) months are marked with a hatched (white) background. \textbf{(a)} All CONUS hourly samples; \textbf{(b)} subset of samples for gauges located between 125-100\(^{\circ}\)W; \textbf{(c)} subset of samples for gauges located between 100-67\(^{\circ}\)W.}
    \label{fig:timeseries_and_intensity}
\end{figure*}

\subsection{MRMS QPE skill: CONUS, Jan. 2021-Sep. 2026}

Skill of the MRMS Radar Only QPE for liquid precipitation was modulated by location—and transitively by terrain, radar coverage, and precipitation regimes—as well as seasonality during the 2020s. Regarding location, many factors known to degrade radar rainfall estimates—including beam blockage, ground scattering, and overshooting of warm- and cool stratiform rainfall—are exacerbated by the complex mountainous terrain of the Intermountain West \citep{Cocks2016, Martinaitis2020}. This fact can be clearly observed in Figure \ref{fig:mrms_conus_mean_bias}, which shows the annual per-gauge MRMS mean bias ratio during the year 2025. West of 100\(^{\circ}\)W, MRMS experienced pervasive underestimation biases—including within coverage gaps spanning the Four Corners region, central Utah and central Idaho—and in mountainous terrain such as Northern California and the Pacific Northwest. In contrast, MRMS had a slight wet bias in the East during 2025, with the greatest overestimation occurring in the Upper Midwest and Southern United States. Moreover, biases followed clear seasonal trends; across CONUS, MRMS underestimated rainfall during the 2025 cool months (November–March), worst of all in December (MBR 0.81), and overestimated rainfall in the warm months (MBR 1.07), peaking in July (MBR 1.24; Figure \ref{fig:mrms_conus_mean_bias}c–n).

\begin{figure*}[tbp]
    \centering
    \includegraphics[width=0.9751\linewidth]{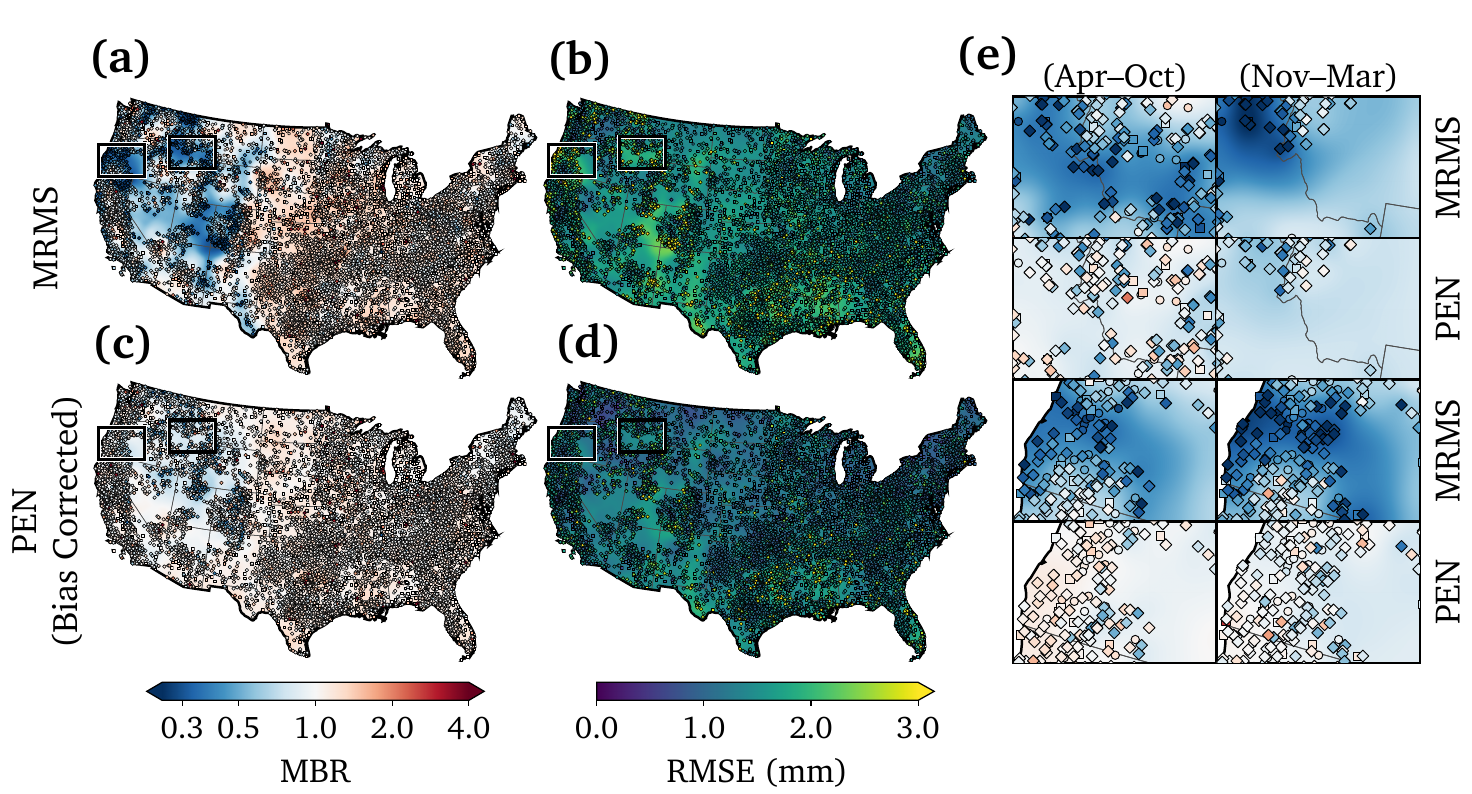}
    \caption{Gauge stations with at least 10 records corresponding to the HADS, ASOS, and GHCNh networks plotted as diamonds, squares, and circles respectively. (Left) MRMS annual mean bias ratio for hourly wet rainfall samples during 2025 before \textbf{(a)} and after \textbf{(c)} the application of PEN point bias corrections to all hourly samples. Similarly, annual MRMS RMSE before \textbf{(b)} and after \textbf{(d)} PEN bias corrections. (Right) \textbf{(e)} Zoomed-in view of warm-season (Apr–Oct) and cool-season (Nov–Mar) mean bias ratio before (MRMS) and after (PEN) bias correction in the northern Rockies (top) and southwest Oregon (bottom), outlined in (a)–(d).}
    \label{fig:mrms_versus_dfm_maps}
\end{figure*}

Examining all wet hours from January 2021 to September 2026, we observe the same cyclical, seasonal trend where MRMS suffers slight wet biases in the warm months and larger dry biases during the cool season (Figure \ref{fig:timeseries_and_intensity}a). While MRMS was nearly unbiased over CONUS during our study period, achieving 1.3\% underestimation (MBR 0.99), the radar only QPE underestimated by 23.2\% (MBR 0.77) West of 100\(^{\circ}\)W. Underestimation in the West remained fairly consistent year-to-year, improving slightly from an MBR of 0.72 in 2021 to an MBR of 0.75 in 2025. Moreover, MRMS scatter, as measured by correlation coefficient, was greater in the West (CC 0.48) compared to the East (CC 0.71). Several factors partially explain seasonal and regional trends in MRMS skill. As expected, underestimation biases worsened with distance from the nearest NEXRAD tower; samples taken at a distance of \(\le\)45 km (\(>\)127 km) scored an MBR of 1.10 (0.78). Similarly, overall sampling quality measured by the MRMS Radar Quality Index (RQI) predicted QPE skill well; wet samples with an hourly median RQI of \(\ge\)0.95 (\(\le\)0.2) yielded an MBR of 1.10 (0.38). Of the four rainfall types assigned to hourly samples in our dataset—including stratiform, bright band, warm rain (inc. tropical), and convective—stratiform rainfall dominated, comprising 83.1\% of wet hours. MRMS produced small overestimates of convective and warm rain samples, scoring MBRs of 1.13 and 1.12, respectively, and small underestimates of bright band samples (MBR 0.88); performance on stratiform rainfall was nearly unbiased (MBR 0.97). We also analyzed the majority retrieval type applied to hourly wet samples. Here, the majority of rainfall estimates were generated with \(R(Z)\) retrievals (MBR 0.86); closer to the radar tower, MRMS version 12.2 preferentially applies \(R(A)\) relations (MBR 1.11) because of their practical immunity to partial beam blockage or radar miscalibration. The majority of remaining QPE samples were generated with hybrid \(Z\)-\(A\) relations, which performed comparably to \(R(A)\) wet samples. We note that \(R(Z)\) underestimation can be largely explained by selective application of these relations \textit{above} the melting layer. Consequently, neither precipitation type nor retrieval type offers the explanatory power of RQI, for example, regarding radar rainfall errors. Overall, our results support the view that while MRMS is highly reliable in the eastern U.S., underestimation biases have been persistent in the West in the 2020s, and that these biases are most severe during the cool season in radar coverage gaps or in areas of complex mountainous terrain.

\subsection{Method intercomparisons}

We compare probabilistic bias corrections generated by PENs to two radar rainfall error models previously developed for NEXRAD: the product error decomposition scheme (PED) from \cite{Ciach2007} and a modified version of the PRORATE model from \cite{Kirstetter2015}. Recall that PEDs are quite similar to PENs, with the exception that the terms \(h\) and \(e\) are approximated \textit{empirically} over a training set, whereas we model each term using a neural network. In contrast, PRORATE models the conditional distribution of true \textit{precipitation rates} using GAMLSS \citep{Rigby2005}, a flexible technique for probabilistic regression. In both papers, the authors partition their datasets using two explanatory variables; for example, \cite{Ciach2007} fitted 10 models to unique warm/cool season and radar-distance zone combinations, while PRORATE fitted 6 models stratified by precipitation typology conditioned on radar reflectivity. PEDs are relatively simple to formalize and train in comparison to GAMLSS models; GAMLSS models are themselves still more parsimonious than a neural network. Our goal in including these baselines is to determine whether the added parameter count, training costs, and interpretability tradeoffs of neural networks are avoidable through the application of existing methods.

\begin{figure*}[!tbp]
    \centering
\includegraphics[width=0.9797\linewidth]{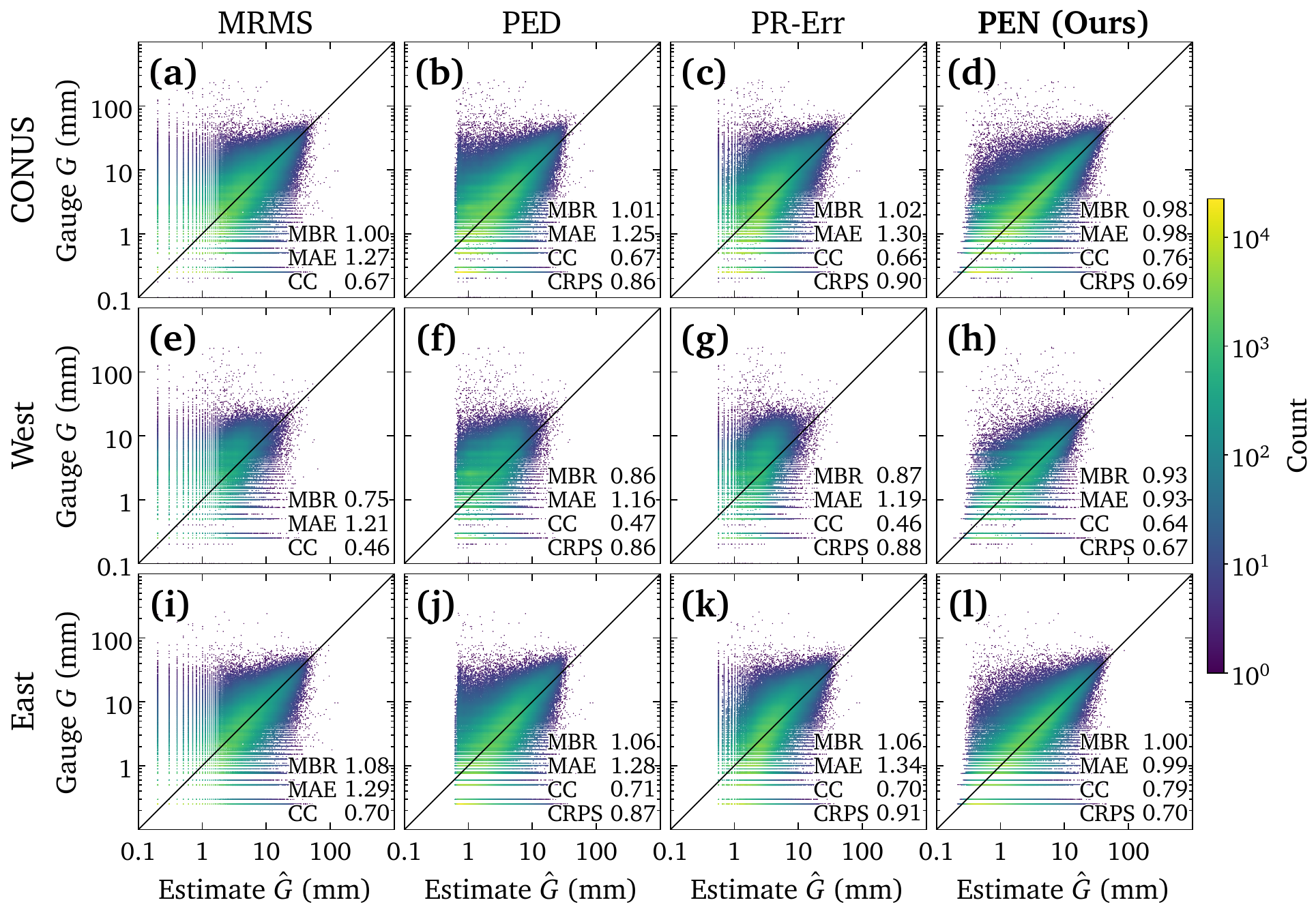}
    \caption{Scattergrams of hourly gauge-accumulations (y-axis) and corresponding point estimates (x-axis) generated by MRMS and probabilistic bias correction methods during 2025. Results stratified by region: \textbf{(a-d)} CONUS, \textbf{(e-h)} West, and \textbf{(i-l)} East.}
    \label{fig:all_methods_scattergrams}
\end{figure*}

Here we have attempted to make the minimum required changes to each baseline to achieve the strongest possible out-of-distribution performance on our task formulation and dataset. Most notably, given that PRORATE was originally developed for precipitation \textit{rate} estimation, we choose to report a PRORATE-inspired error quantification method (PR-Err) in subsequent intercomparisons. As in the original paper, we fit precipitation type-conditioned models with GAMLSS, using the MRMS QPE (\(R^*\)) as the primary explanatory variable; we find that replacing radar reflectivity summary statistics with \(R^*\) yields superior performance at hourly accumulation windows and beyond. Our reimplementation of PED required less modification; still, we stress that PEDs were originally developed under a different set of computational constraints, and that all intercomparisons reported here must be considered in this context. All baselines are developed using identical training, validation, and testing splits as PEN, including identical quality controls and held out gauges. Together, PED and PR-Err comprise two practical and statistically rigorous alternatives to PENs for probabilistic radar rainfall error quantification.

\subsection{Bias correcting hourly MRMS wet samples; CONUS, 2025}

Trained PENs substantially improve systematic regional and seasonal QPE biases when applied to held-out data. In Figure \ref{fig:mrms_versus_dfm_maps}a–d, we visualize the annual, hourly per-gauge MBR and RMSE of MRMS (top) and bias-corrected samples generated using PEN point estimates (bottom) during all of 2025. Across CONUS, approximately 75\% of gauge sites saw improvements in MBR during this period (i.e., biases moved closer to unity), with MBR pooled over samples in the West rising from 0.75 to 0.93 after bias correction. Results for MRMS, PENs, and baselines applied to \textit{all} hourly samples from 2025 are reported in Figure \ref{fig:all_methods_scattergrams}. Across the West, PENs ameliorate systematic underestimation, elevating MBR from 0.75 to 0.93 while reducing MAE by 23.2\% and improving CC by 38.7\%; PED and PR-Err manage only to partially reduce bias in the West, scoring an MBR of 0.86 and 0.87, respectively. Scattergram figures also illustrate the principal strength of machine learning models at reducing scatter on regression tasks; PENs achieve 23.0\% overall reductions in MAE across CONUS, whereas PED and PR-Err do not materially reduce scatter. When evaluating our model using the 2,786 gauges held out during training and validation, PEN improvements over MRMS are virtually identical. These results provide cursory evidence that PENs have learned general relationships between their inputs and hourly rainfall accumulations, and that these representations transfer to novel events in space and time. 

\begin{figure*}[htbp]
    \centering
    \includegraphics[width=1.0\linewidth]{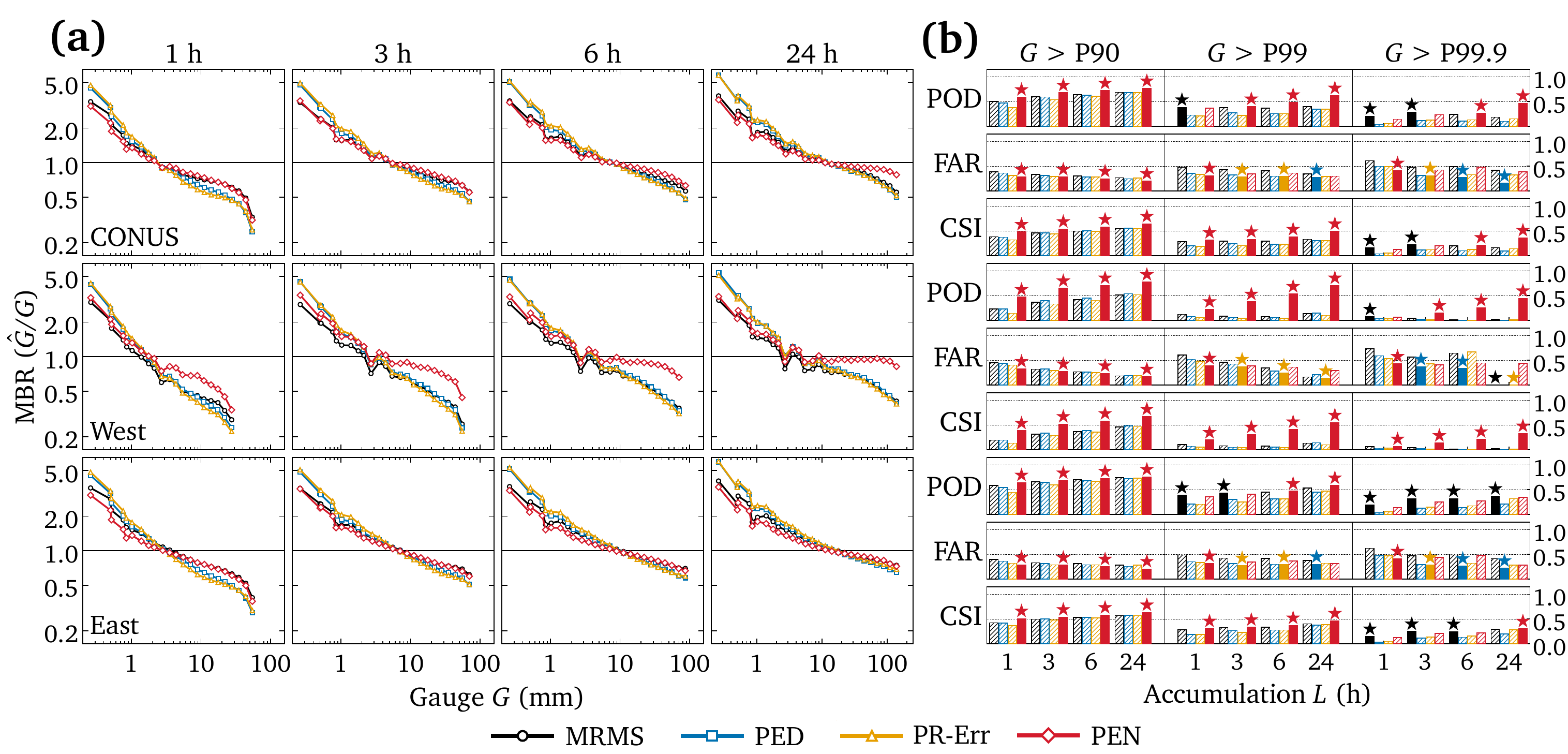}
    \caption{
    \textbf{(a)} Conditional mean bias ratio (MBR) of point rainfall estimates versus gauge accumulations during 2025; MRMS and probabilistic bias correction models evaluated using (left-to-right) hourly, 3 hour, 6 hour, and daily accumulations stratified by region (top-to-bottom): CONUS, West (125-100\(^{\circ}\)W), and East (100-67\(^{\circ}\)W); black trend lines indicate no bias.
    \textbf{(b)} Corresponding probability of detection (POD), false alarm ratio (FAR), and critical success index (CSI) for each estimator, stratified by region as in (a). (Left-to-right) Scores calculated using samples with gauge accumulations greater than or equal to each region's 90th, 99th, and 99.9th percentiles during 2025, respectively. Best results per stratum denoted with solid bars and a star.}
    \label{fig:mrms_versus_dfm_lineplots}
\end{figure*}

The conditional bias of a radar rainfall estimator is an important indicator of operational utility, especially regarding QPE skill during heavy rainfall events. During 2025, across CONUS, MRMS consistently overestimated relative to small, hourly gauge accumulations (MBR 2.33 for \(0.1 < G \le 1 \)) and underestimated heavy hourly rainfall events (MBR 0.47 for \(G > 30\)). None of the statistical models we tested substantially improved MRMS conditional biases across CONUS, and all baselines actually exacerbated biases for hourly rainfall \(G \ge 10\) mm hr\(^{-1}\) (Figure \ref{fig:mrms_versus_dfm_lineplots}). However, when subsetting by wet hours in the West, PENs consistently reduced hourly conditional underestimation relative to MRMS; for example, PENs raised MBR in the stratum \(10 < G \le 20 \) from 0.42 to 0.58; all other methods produce nearly identical conditional biases in the West to MRMS. At longer accumulation windows of 3 hours, 6 hours, and daily timescales, PEN improvements in conditional bias in the West steadily grow relative to MRMS and other baseline methods, nearly eliminating biases for \(G > 5\) mm day\(^{-1}\), for instance.

When examining the POD, FAR, and CSI of point estimates of various methods stratified by rainfall intensity and region, a similar picture emerges. PEN point estimates outscore all other methods across all metrics and regions for \(G \ge \) P90. When conditioning on extreme rainfall \(G \ge\) P99, PENs achieve the best CSI across CONUS at every accumulation window. In the Western U.S., at \(G \ge\) P99, PENs achieve the best CSI by far for all timescales. In contrast, for upper echelon events (\(G \ge\) P99.9), MRMS scores the best overall CSI at 1-hour and 3-hour accumulation windows, and PEN point estimates score best at 6-hour and daily accumulations. Once again, PEN gains over MRMS are largely driven by strong performance in the West, where PENs achieve CSI values vastly exceeding all other estimators at 3-hour accumulations and beyond. Statistical estimators of radar rainfall accumulations can suffer from fundamental trade-offs between conditional bias and variance when trained to minimize an MSE objective function \citep{Ciach2000}. This property can exacerbate underestimation of high-intensity rainfall. Based on our results, it appears that PEN point estimates offer clear advantages over uncorrected MRMS accumulations in the West, indicating that our model has learned to supplement obfuscated radar guidance with auxiliary variables. However, physically based retrievals remain competitive with or even superior to statistical bias corrections, especially at shorter accumulation windows in the East.

\subsection{Case studies}

\subsubsection{Pacific Northwest, 8-9 December 2025}

\begin{figure*}[tbp]
    \centering
    \includegraphics[width=0.86\linewidth,height=1.0\textheight,keepaspectratio]{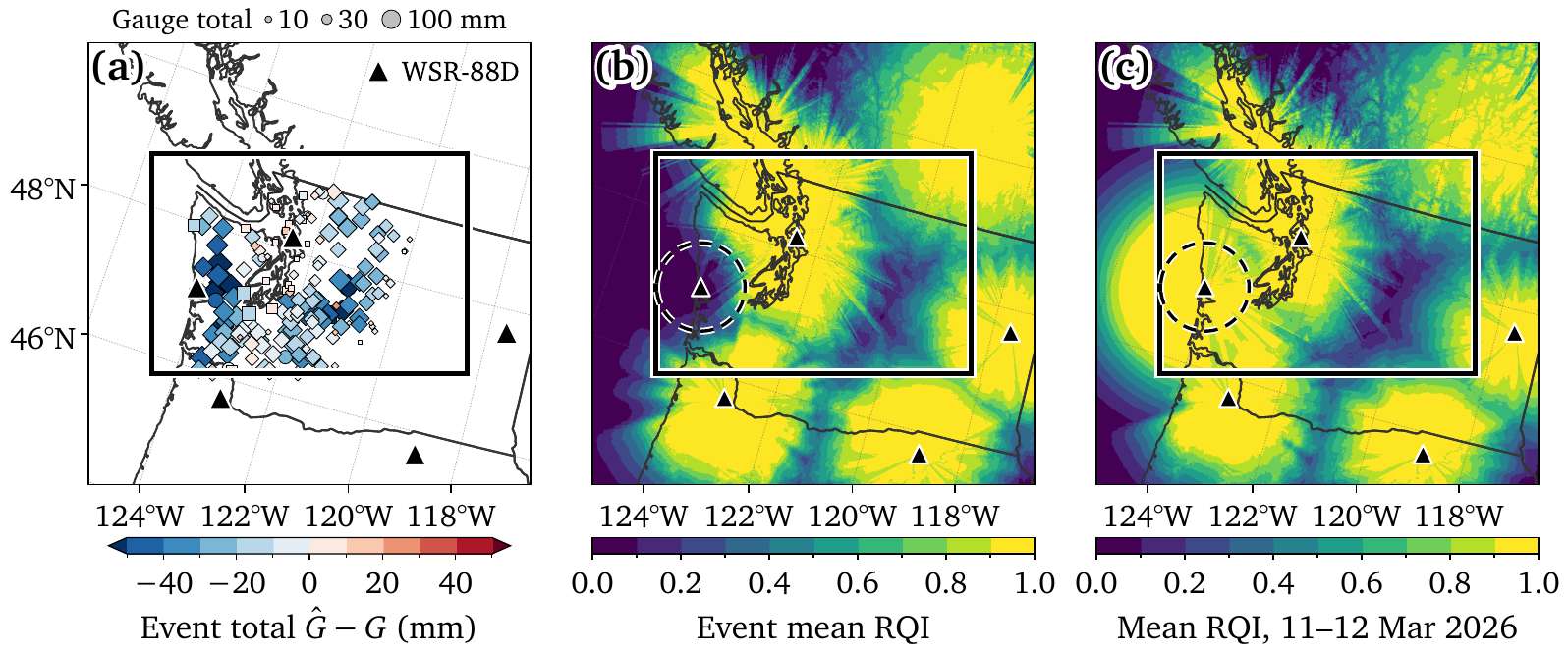}
    \caption{Pacific Northwest case study; data shown for hours ending 2100 UTC 8 December--0500 UTC 9 December 2025; 45.8$^\circ$--50.0$^\circ$N, 118.2$^\circ$--125.9$^\circ$W. \textbf{(a)} Black rectangle encloses case study region. Rain gauges colored by event total additive MRMS bias and sized proportionally to  total gauge accumulation. WSR-88D radar sites drawn as black triangles with white trim. \textbf{(b)} Mean MRMS RQI fields for the event duration; dashed black circle with white trim denotes immediate radius around KLGX. \textbf{(c)} Same as (b) but for a representative period during which KLGX was ingested into MRMS.}
    \label{fig:cs_supporting_pacific_northwest}
\end{figure*}

On 8 December 2025, an atmospheric river (AR) event brought widespread, sustained warm stratiform rainfall to the Pacific Northwest, particularly along the windward slopes of the Olympic Peninsula. Here, mean hourly gauge accumulations between 2100 UTC 8 December and 0500 UTC 9 December were \(\sim\)4.8 mm, with event totals reaching as high as 100 mm along the coast. The MRMS radar-only QPE suffered a persistent underestimation bias throughout the event, scoring an MBR of 0.57 relative to gauges (43\% underestimation) and a poor CC of 0.35. Dry biases were most severe on the Pacific Coast, within the Olympic Peninsula, and in the Willapa Hills; in contrast, per-gauge biases scored near unity in the Puget Sound lowland (Fig. \ref{fig:cs_supporting_pacific_northwest}a). A primary cause of MRMS underestimation is quite clear in this case; the KLGX radar site was excluded from the MRMS mosaic during the winter of 2025 (Fig. \ref{fig:cs_supporting_pacific_northwest}b,c). Consequently, MRMS Radar Quality Index (RQI) values sat near zero within 25 km of KLGX, and we may safely assume that poor radar sampling contributed to radar rainfall errors in this instance.

\begin{figure*}[!htbp]
    \centering
    \includegraphics[width=\linewidth]{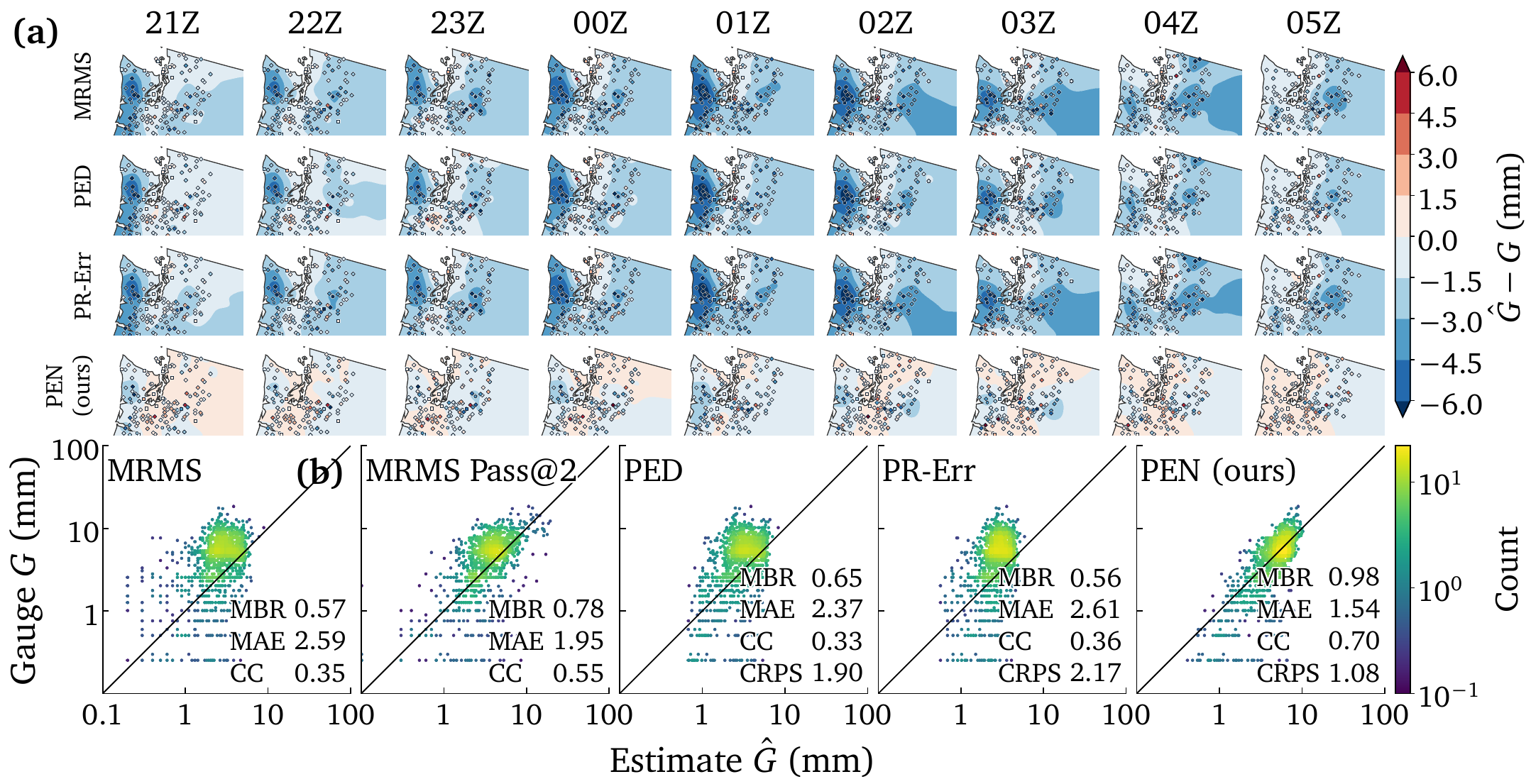}
    \caption{Pacific Northwest case study; data shown for hours ending 2100 UTC 8 December--0500 UTC 9 December 2025; 45.8$^\circ$--50.0$^\circ$N, 118.2$^\circ$--125.9$^\circ$W. \textbf{(a)} MRMS, baseline, and PEN per-gauge hourly additive errors calculated using point estimates with spatially interpolated backgrounds; columns show successive hours. \textbf{(b)} Scattergrams comparing gauge accumulations (y-axis) with hourly point estimates (x-axis) over all nine hours for MRMS, the gauge-adjusted MRMS Pass@2 QPE, and each bias correction method.}
    \label{fig:cs1}
    \vspace{1.00pt}
\end{figure*}

Application of previously proposed radar error models offers some, but insufficient, relief from MRMS underestimation biases. PED improves event-total MBR from 0.57 to 0.65 while reducing MAE from 2.59 mm to 2.37 mm; samples bias-corrected with PR-Err score nearly identically to the uncorrected MRMS QPE. Remarkably, application of probabilistic bias corrections using our PEN models nearly eliminates overall bias (raising event-total MBR to 0.98; Fig. \ref{fig:cs1}) although (1) this event belongs to our testing period, (2) \(\sim\)20\% of gauges reported here are unseen during training \textit{or} validation and (3) KLGX was \textit{operating normally for the vast majority of the training period}. PEN-corrected samples also enjoy a 40.7\% reduction in MAE and more than double the MRMS correlation coefficient (improving from 0.35 to 0.70). For the 90 gauge hours recorded near KLGX, MBR increased from 0.29 to 0.74. Moreover, our model's event total MBR, MAE, and CC improve over the gauge adjusted MRMS Pass@2 QPE, made available with at least one hour of latency. Here, PENs produce spatially and temporally consistent reductions in underestimation bias during a high-impact event that lies far outside our training and validation data.

\begin{figure*}[tbp]
    \centering
    \includegraphics[width=0.86\linewidth,height=0.94\textheight,keepaspectratio]{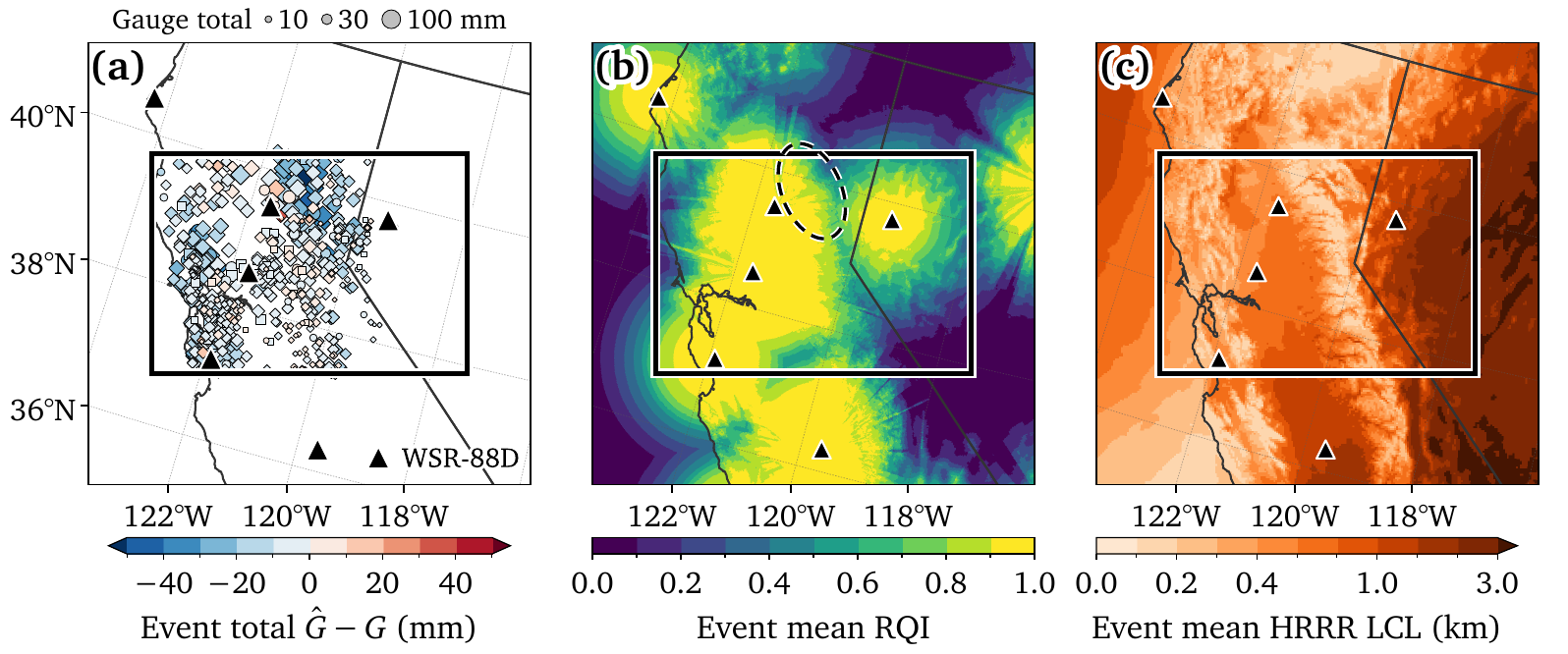}
    \caption{As in Fig.~\ref{fig:cs_supporting_pacific_northwest}, but for the Northern California case: hours ending 2100 UTC 4 February--0500 UTC 5 February 2025; region of interest 36.7$^\circ$--41.0$^\circ$N, 117.4$^\circ$--124.0$^\circ$W. \textbf{(b)} Black dashed oval with white trim denotes area of degraded performance northeast of the KBBX radar site. \textbf{(c)} Event mean HRRR lifted condensation level (LCL) in km AGL.}
    \label{fig:cs_supporting_norcal}
\end{figure*}

\begin{figure*}[tbp]
    \centering
    \includegraphics[width=\linewidth]{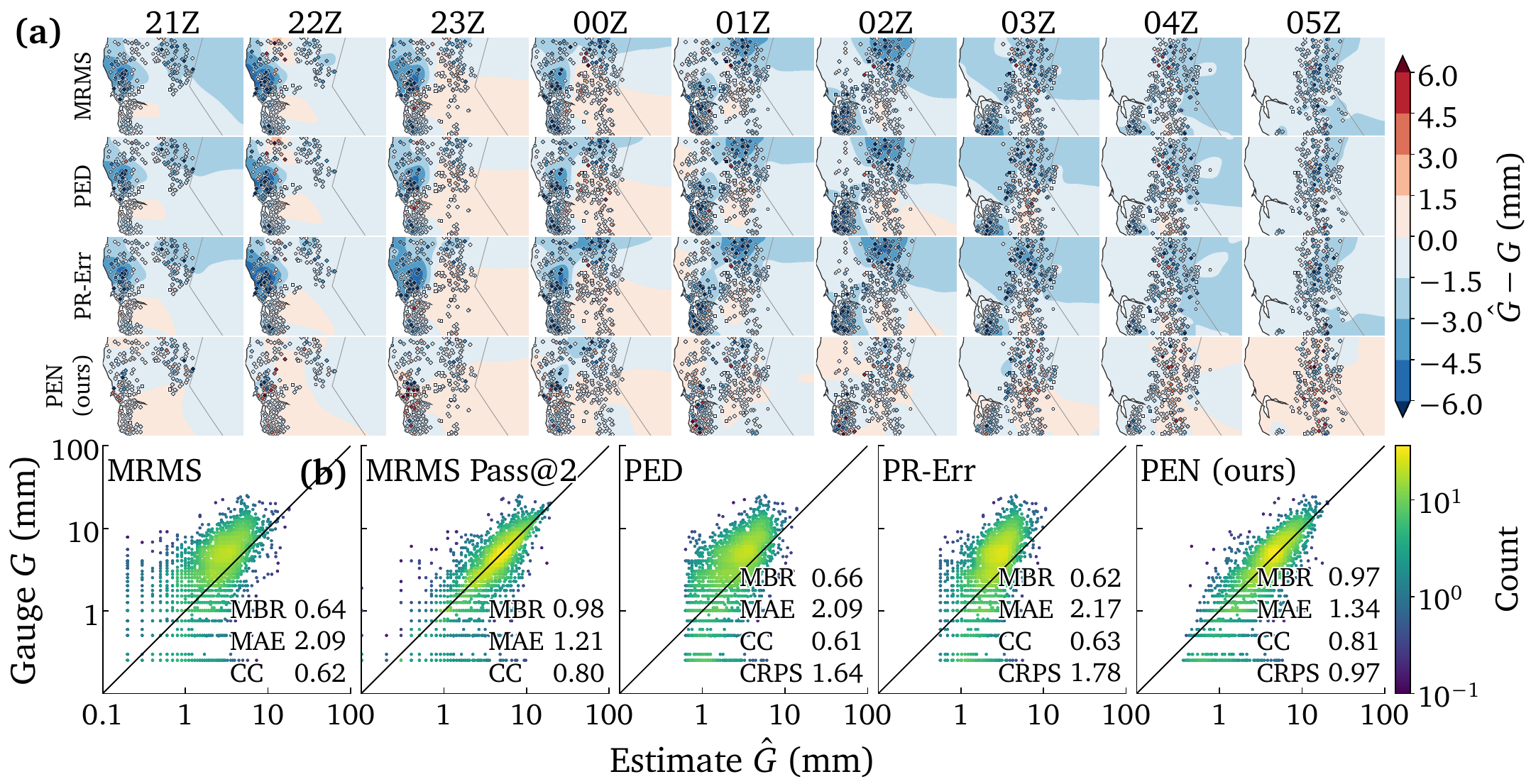}
    \caption{As in Fig.~\ref{fig:cs1}, but for Northern California hours ending 2100 UTC 4 February--0500 UTC 5 February 2025; 36.7$^\circ$--41.0$^\circ$N, 117.4$^\circ$--124.0$^\circ$W.}
    \label{fig:case_study_northern_california}
\end{figure*}

\subsubsection{Northern California, 4-5 February 2025}

On 4 February 2025, another AR impacted the West Coast of the United States, bringing several consecutive hours of moderate rainfall to Northern California, with the heaviest rainfall impacting the western slopes of the Sierra Nevada mountains. Roughly 78\% of MRMS scans comprising the 3509 wet hours of this event were classified as warm stratiform rainfall, and bright band rainfall made up most of the remaining scans. Here, MRMS suffered an event underestimation bias of 36\%, albeit with an acceptable CC of 0.62 (Fig. \ref{fig:cs_supporting_norcal}a). Unlike the Pacific Northwest event, radar coverage was generally good at gauge sites (median RQI 0.95). Despite relatively low scanning heights, biases during this event exceeded both regional and seasonal averages. A plausible explanation for systematic underestimation here could be a combination of efficient warm rain processes and below-beam growth, especially in complex terrain. This hypothesis is supported by the extremely shallow cloud bases predicted by the HRRR to the northeast of KBBX in the area of greatest underestimation (Fig. \ref{fig:cs_supporting_norcal}c). This case is representative; radar rainfall errors along the West Coast are often multifactorial, lacking a clear, singular point of physical origin.

\begin{figure*}[tbp]
    \centering
    \includegraphics[width=0.86\linewidth,height=0.94\textheight,keepaspectratio]{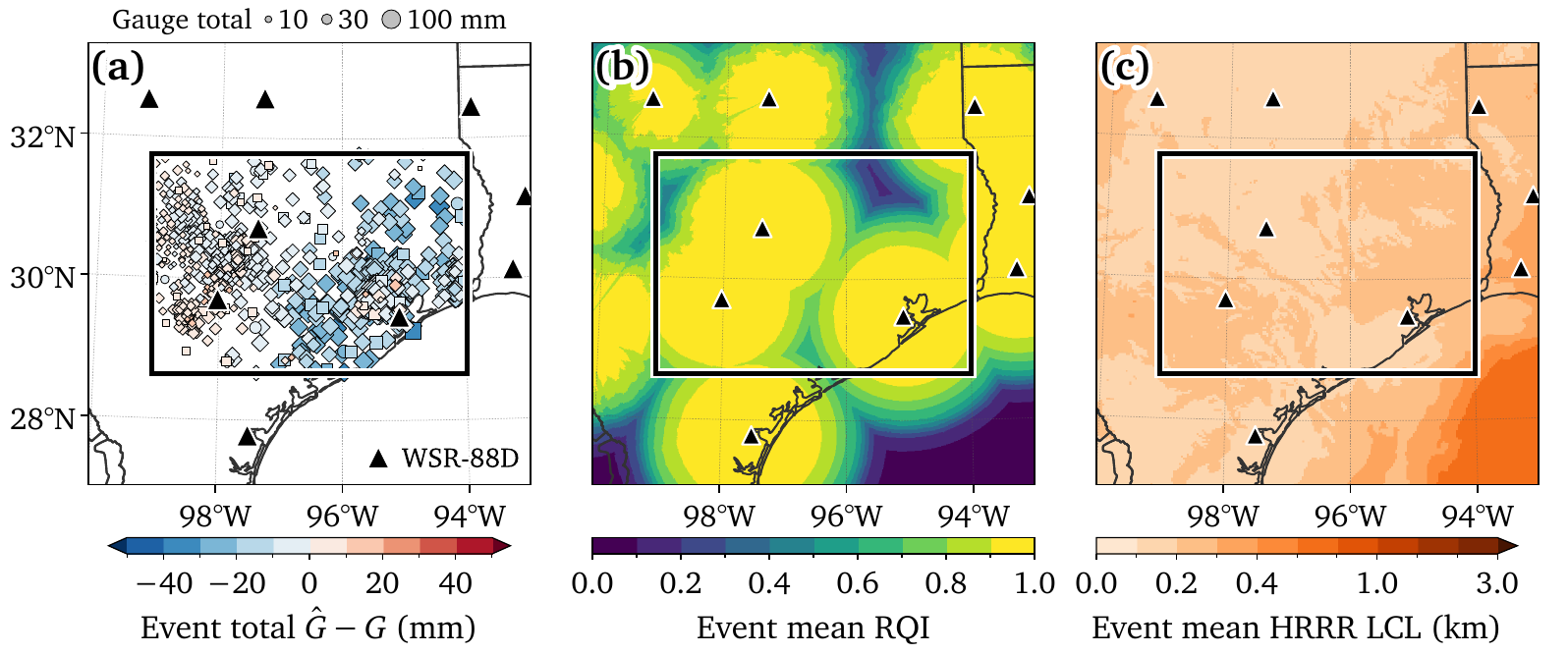}
    \caption{As in Fig.~\ref{fig:cs_supporting_norcal}, but for the Central and Southeast Texas case: hours ending 2200 UTC 9 January--0600 UTC 10 January 2025; 28.6$^\circ$--31.8$^\circ$N, 93.9$^\circ$--99.2$^\circ$W.}
    \label{fig:cs_supporting_central_texas}
    \vspace{4.60pt}
\end{figure*}

Unlike the baselines, point estimates from PENs nearly eliminate event systematic bias, raising MBR from 0.64 to 0.97 (Fig. \ref{fig:case_study_northern_california}). PENs also achieve a 35.8\% reduction in MAE and a jump to 0.81 CC for hourly wet samples. When selecting on moderate-intensity rainfall (\(G \ge 10\) mm hr\(^{-1}\)), PEN improves conditional biases from the MRMS MBR of 0.43 to 0.73. Once again, hourly point estimates from PENs approach the quality of the MRMS Pass@2 product, lagging behind only slightly in MAE. Our model's probabilistic estimates also yielded CRPS improvements of 41\% over the next best baseline, indicative of well-calibrated uncertainty estimates. PEN gains over MRMS were consistent when evaluating strictly on the 121 held-out gauges in this case; in fact, our model achieves better MAE and CRPS over this population. In northern California, PENs appear to leverage prior information on persistent regional biases, terrain features, and supplemental context describing warm rain processes to apply skillful, dynamic bias corrections on an hour-to-hour basis.

\subsubsection{Southeast Texas, 9-10 January 2025}

Widespread cold rain impacted areas of southeast and central Texas in early January 2025. Over 83\% of 2-minute samples making up the liquid wet hours of this event were classified by MRMS as bright band stratiform rainfall. The MRMS team has published a considerable volume of work devoted to correcting \textit{overestimation} in the bright band associated with physically unrealistic spikes in reflectivity \citep[e.g.,][]{Zhang2010}. Nonetheless, MRMS underestimated total rainfall during this event by 28\%, despite an event median RQI of 1.0 (Fig. \ref{fig:cs_supporting_central_texas}b) and median beam height of just 0.3 km. Once again, cursory evidence from the HRRR suggests extremely low cloud bases and efficient rain processes as culprits for widespread underestimation (Fig. \ref{fig:cs_supporting_central_texas}c), in this case in a region characterized by flat, homogeneous terrain. However, given that underestimation biases are clustered around KHGX, errors caused by a wet radome or persistent calibration issues may be of primary concern here. Biases related to instrumentation are highly varied and typically elude physical descriptions; therefore, these events are primary candidates for the application of statistical bias correction methods.

\begin{figure*}[tbp]
    \centering
    \includegraphics[width=\linewidth]{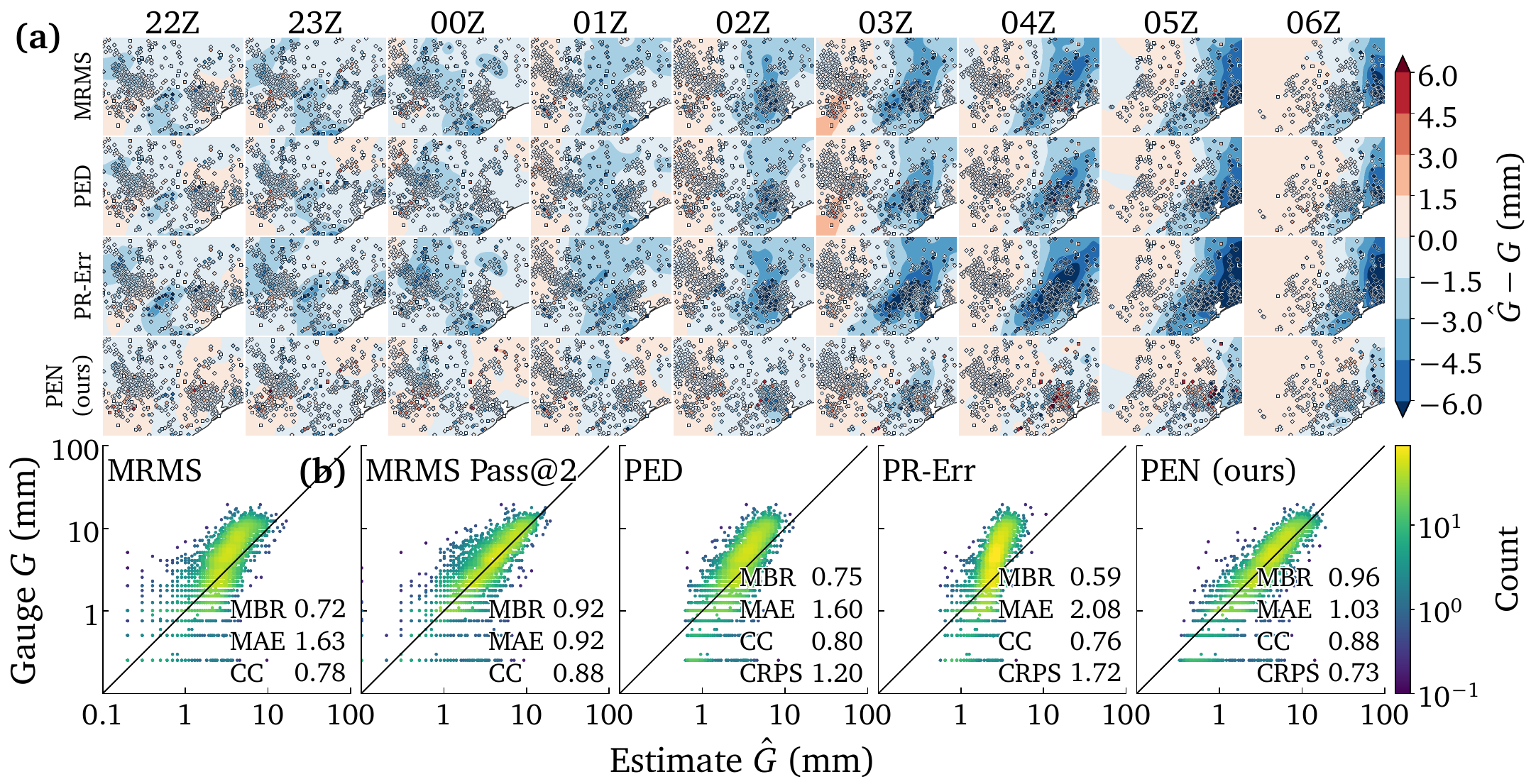}
    \caption{As in Fig.~\ref{fig:cs1}, but for Central and Southeast Texas hours ending 2200 UTC 9 January--0600 UTC 10 January 2025; 28.6$^\circ$--31.8$^\circ$N, 93.9$^\circ$--99.2$^\circ$W.}
    \label{fig:case_study_central_texas}
\end{figure*}

PEN bias-corrected hourly samples nearly eliminate systematic dry biases in this case, raising event total MBR to 0.96 (Fig. \ref{fig:case_study_central_texas}). Simultaneously, our model reduces event MAE by 37.1\% while raising CC from 0.78 to 0.88, indicative of broad improvements to hourly QPE skill. Moreover, PENs achieve a 39\% improvement over the next best event CRPS, achieving a score of 0.73 mm. A large fraction of these improvements can be attributed to aggressive PEN corrections applied in southeast Texas between 0200 and 0600 UTC; in some instances, our model overcorrects samples in the immediate vicinity of KHGX at 0400 UTC. PEN skill remains nearly identical across all metrics when selecting on the 200+ held-out gauges comprising this event. This case illustrates that significant underestimation of near-surface rainfall need not be confined to complex mountainous terrain. Even when MRMS radar coverage is quite good, underestimation biases may occur owing to a convergence of factors spanning atmospheric conditions and instrumentation issues. The inherent complexity of radar rainfall errors motivates the application of large, multivariate models capable of offsetting multiple error sources simultaneously across a range of locations and novel scenarios.

\begin{figure*}[t]
    \centering
    \includegraphics[width=\linewidth]{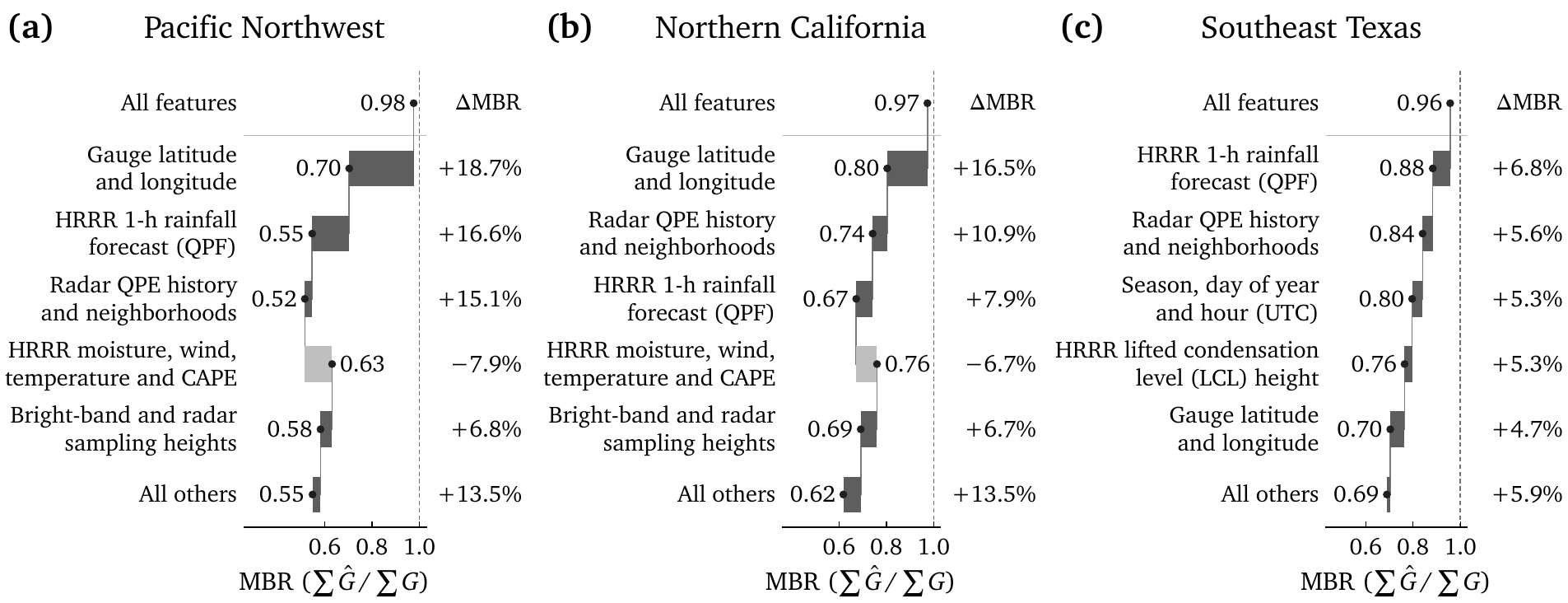}
    \caption{Waterfall plots of the relative contribution of major input feature groups to deterministic PEN bias corrections; mean bias ratios (MBRs) estimated with SHAP for the case studies shown in \textbf{(a)} Fig.~\ref{fig:cs1}, \textbf{(b)} Fig.~\ref{fig:case_study_northern_california}, and \textbf{(c)} Fig.~\ref{fig:case_study_central_texas}. (\(\Delta\text{MBR}\)) Estimated percent change in MBR relative to typical (randomly sampled) conditions.}
    \label{fig:pen_lime_waterfall}
\end{figure*}

\subsubsection{Calculation of SHAP values to interpret PEN deterministic bias corrections}

To investigate PEN model behavior—including the relative contributions of input features to its multiplicative bias corrections—we calculated SHAP values of the model input features for each of our three case studies listed above \citep{Lundberg2017}. SHAP is an explainable AI technique (XAI) that employs a linear modeling framework to compute feature importance scores for a black-box model around some local input region. In this study, we fit linear models to predict changes in the log-transform of MBR for each event (\(\log ( \sum \hat{G} / \sum G ) \)) given typical and event-specific input feature values to PENs. Here we defined 12 groups of features organized by categories like ``gauge latitude and longitude'' both for visualization purposes and to reduce computational burden. By exponentiating the SHAP values, we can estimate the relative correction factor contributed by each feature group for a particular event.

First, for the Pacific Northwest case, location-related features provided the largest share of the total positive bias correction (Fig. \ref{fig:pen_lime_waterfall}a), with HRRR QPF and radar QPE features making up much of the remaining correction. Had we replaced gauge latitude and longitude with typical values from the training set, the event MBR would have fallen from 0.98 to 0.70. Replacing the HRRR QPF as well would have reduced MBR to 0.55. Similarly, for the Northern California case, our PEN models leverage location, radar QPE, HRRR QPF, and MRMS bright band and sampled height fields to apply a widespread positive correction to MRMS (Fig. \ref{fig:pen_lime_waterfall}b). As previously mentioned, the Southeast Texas case is more nuanced in terms of underlying QPE error sources. Unlike in typical dry bias events along the West Coast, radar coverage was excellent during this event. Here PENs rely largely on the HRRR QPF to apply a positive correction, with smaller contributions coming from radar QPE, season and hour, and location (Fig. \ref{fig:pen_lime_waterfall}c). Notably, HRRR LCL height also ranked among the most important features in this case (\(+5.3\%\)); this observation is consistent with the overshooting of shallow precipitation processes being a source of underestimation. Curiously, precipitation type and retrieval type fail to rank among the top five features in all case studies. These features may still be physically important, but may be redundant or strongly correlated with other auxiliary features. In summary, interpretability analysis suggests that PENs rely strongly on the HRRR QPF and regional biases to correct MRMS underestimation.

\section{Discussion and conclusions}

To make radar rainfall estimates practically useful, it is standard practice to project these data onto discrete grids and provide only a ``best-guess'' estimate of rainfall at each pixel. In reality, precipitation estimation with weather radars is an uncertain process owing to variations in coverage, terrain, and precipitation processes across the United States. This work examined the performance of the MRMS radar QPE, a ubiquitous dataset in hydrology, using a large number of quality-controlled rain gauges widely covering CONUS. From 2021 to 2026, it was observed that systematic underestimation of rainfall occurred persistently in the Western U.S., impacting large regions including California, the Four Corners region, and the Pacific Northwest. These biases appear to be the result of radar coverage gaps and overshooting of shallow precipitation processes—most commonly in complex mountainous terrain. Further complicating matters, while patterns of underestimation obeyed broad regional and seasonal patterns, both systematic and random QPE errors varied between events and arose from unique, interacting factors, such as radar outages and non-representative physical relations. Such effects are difficult to model using existing statistical approaches.

Given the uncertainty inherent in most precipitation observing networks, we argue that ideal QPE products should be both unbiased and probabilistic, enabling quantitative descriptions of uncertainty across spatial and temporal scales. However, to satisfy both these demands requires flexible and computationally inexpensive models of radar rainfall error and its covariates. Deep learning approaches are attractive in this case for two reasons: (1) they cheaply model interactions between high-dimensional, spatiotemporal features (e.g., multiple frames of QPF fields) and (2) they easily extend to probabilistic tasks. These advantages motivate us to propose \textit{product error networks} (PENs): a probabilistic framework for hourly bias correction of the MRMS QPE with neural networks. Applications of PENs to MRMS yield broad improvements in both deterministic and probabilistic skill on a full year of test data and several thousand held-out gauges. What's more, our approach outperformed existing probabilistic baselines while learning to correct regional, seasonal, terrain, and instrumentation-related biases. These results indicate that neural networks are competitive with classical approaches for holistic, statistical characterization of the radar rainfall error structure.

Several limitations of the present study are worth mentioning. First, we restrict our analysis to liquid, wet rainfall hours. This necessarily excludes analysis of graupel, snow, and hail typologies, which comprise a significant portion of total global precipitation and weather-related economic impacts \citep{Heymsfield2020}. Future work can aim to fill this gap using specialized instruments for solid precipitation (e.g., snow gauges with wind shields, heated gauges) combined with physics-based quality controls. Another concern relates to statistical smoothing of extreme precipitation estimates. While PENs outperform MRMS for instances of heavy precipitation (here, the 99th percentile and above), physical relations for extreme hourly rainfall prove superior in the eastern United States. Potential approaches to this issue may include application of frequency-weighted loss functions or mixture-of-experts (MoE) techniques, both of which have shown recent success in precipitation nowcasting \citep{harris2025}. Finally, subsequent work should examine what practical difficulties arise in embedding PENs into an operational forecasting or hydrologic modeling context.

Gridded radar rainfall datasets for CONUS are likely to benefit from robust, statistical descriptions of product errors—encompassing both systematic factors and noise dependent on spatial or temporal scales of analysis. A variety of users rely on these products. Consequently, including probabilistic information in QPEs may benefit a variety of applications—including warning decision support, weather forecasting, and flood modeling—particularly in the western United States. Recently, the MRMS team has taken productive steps to develop machine learning approaches for gap-filling in California \citep{Osborne2023, Osborne2026}. In this paper, we provide evidence that ML-QPE products may also be viable for communities in Oregon, Washington, Idaho, Colorado, and other locations currently located in radar coverage gaps.

\acknowledgments
We thank the following individuals for their discussions and insights: Jian Zhang, JJ Gourley, Race Clark, and Andrew Osborne, as well as Matthew Woods and Stanley Czyzyk. This manuscript also benefited from conversations with Colby Neumann and Geoffrey Walters. Finally, we extend our gratitude to Pierre Kirstetter and Yagmur Derin.

\datastatement
All data used in this study, including GHCNh, IEM ASOS and HADS, MRMS, HRRR, and HOMR archives, are publicly available from \cite{Menne2023GHCNh}, \cite{IEM2026}, \cite{Zhang2016}, \cite{Dowell2022}, and \cite{NCEI2026HOMR}, respectively. 

\FloatBarrier %

\needspace{8\baselineskip}
\appendix[A]
\label{sec:appendix-A}
\appendixtitle{Supplementary details: multi-source dataset construction}

\subsection{Deriving hourly features from sub-hourly fields}
Some hourly auxiliary features are derived from subhourly fields, station metadata, or geographic data. For instance, we summarize MRMS reflectivity and other continuous 2-min fields using their minimum, maximum, median, and population standard deviation over up to 30 scans per hour; no-echo and no-brightband values are excluded from these statistics. Gauge coordinates and elevation come from station metadata; HRRR terrain height is included separately. We also determine the distance to the nearest WSR-88D site listed in NCEI’s Historical Observing Metadata Repository. Additional contextual fields include day of year and season, with April–October (November–March) designated as the warm (cool) season. To derive precipitation-type features from MRMS \texttt{PrecipFlag}, we count intra-hour scans of each type separately (e.g., 3 snow, 0 hail, and 27 stratiform before QC). We take the same approach for summarizing retrieval types from \texttt{SyntheticPrecipRateID}. In subsequent sections, we train and evaluate our probabilistic bias-correction model separately for 1-, 3-, 6-, and 24-h windows. For longer windows, we sum gauge and radar accumulations over hours meeting the wet-hour criterion below within nonoverlapping intervals. Static fields are retained, scan counts and QPF are summed, and hourly fields are summarized by their minimum, maximum, median, and population standard deviation, while subhourly fields are combined from their hourly summaries. These datasets enable us to study MRMS errors across accumulation durations throughout CONUS.

\subsection{Preparing spatial features for the hourly model}

To derive inputs to the hourly variant of PENs, we sampled patches from the 15-min MRMS Radar Only QPE centered on each gauge for the 90 min ending at the close of each gauge-hour. Each patch contains 15\(\times\)15 grid cells and spans 15, 45, or 135 km. We paired these data with 1-h HRRR QPF patches valid for the same hour, sampling the current hourly model cycle (f01) at 45 and 135 km and the previous cycle (f02) at 45 km.

\needspace{8\baselineskip}
\appendix[B]
\label{sec:appendix-B}

\appendixtitle{Implementation details for baseline radar error models}

\subsection{Product error decomposition}

We implement the product-error decomposition (PED) scheme proposed in \cite{Ciach2007}, which begins by removing the systematic bias from a radar rainfall estimator calculated over a training set population:
\begin{equation}
    R = b_{0}R^{*}, \quad G = h(R)e(R),
\end{equation}
where \(R\) once again represents the systematic-bias-corrected MRMS 1-h ``Radar Only'' QPE. For the intercomparisons in the main text, we fitted ten models per temporal accumulation window, with training data stratified by warm/cool season (April--October/November--March) and five radar-distance zones (\(\sim\)45, 70, 95, and 125 km), based on the distance between a rain gauge and the nearest NEXRAD radar site. The distortion factor \(h(R)\) is then estimated with an Epanechnikov kernel \citep{Epanechnikov1969}, which assigns training window \(i\) the weight \(w_i(R)\) for \(R/k \le R_i \le kR\) and zero otherwise, where the bandwidth \(k > 1\) sets the width of the neighborhood. The distortion function can then be expressed as the weighted average gauge accumulation within a neighborhood:
\begin{equation}
    h(R) = \frac{\sum_i w_i(R) G_i}{\sum_i w_i(R)}.
\end{equation}
Here, we selected \(k\) by minimizing CRPS on the validation set. The distortion function is used as the PED point estimate of gauge accumulation, while the remaining random error component is represented as the ratio of each training gauge accumulation to the distortion function:
\begin{equation}
    e_i = \frac{G_i}{h(R_i)}.
\end{equation}
Consequently, we can write the PED predictive cumulative distribution function from which we derive probabilistic estimates as follows:
\begin{equation}
    F_G(g \mid R)
    = \frac{\sum_i w_i(R) H\!\left(g - h(R)e_i\right)}
           {\sum_i w_i(R)},
\end{equation}
where \(g\) is the gauge accumulation at which the CDF is evaluated and \(H\) is the Heaviside step function.

\subsection{PRORATE-inspired error model (PR-Err)}
We adapted the PRORATE framework proposed in \cite{Kirstetter2015} to model hourly and multihour MRMS QPE departures from gauge accumulations, using the raw MRMS QPE (\(R^{*}\)) in place of radar reflectivity as the primary explanatory variable. For each unique precipitation typology examined in this study---including stratiform, convective, warm-rain (tropical), and bright-band precipitation---and for each temporal accumulation window, we fitted a two-parameter GAMLSS model. Here, we assigned each window the liquid MRMS PrecipFlag class observed most often across the 2-min scans of its wet hours.

For each class and accumulation window, we fitted normal, lognormal, gamma, Weibull, logistic, and reverse Gumbel distributions, retaining the family with the lowest training Akaike information criterion (AIC). Lognormal distributions were selected for stratiform and bright-band rainfall, and convective and warm-rain samples were fitted with Weibull distributions. We calculate point estimates as the conditional means of the fitted distributions, evaluated numerically. Because we filter out dry samples in which either \(R^*\) or \(G\) is less than 0.1 mm, we found it prudent to fit truncated and untruncated variants of each PR-Err model. That is, in the truncated case, we prevent models from assigning probability mass below 0.1 mm. In all intercomparisons shown in this paper, \textit{we report the best-performing model variant}; predictive means and error distributions are computed from the best-fit distribution for each model corresponding to a unique accumulation window and stratum.

\FloatBarrier %

\bibliographystyle{ametsocV6}
\bibliography{references/precipitation-observations,references/environment-and-hydroclimate,references/rainfall-error-and-uncertainty,references/machine-learning-weather,references/statistical-learning-methods}

\begin{thebibliography}{67}
\providecommand{\natexlab}[1]{#1}
\providecommand{\url}[1]{\texttt{#1}}
\renewcommand{\UrlFont}{\rmfamily}
\providecommand{\urlprefix}{URL }
\expandafter\ifx\csname urlstyle\endcsname\relax
  \providecommand{\doi}[1]{https://doi.org/\discretionary{}{}{}#1}\else
  \providecommand{\doi}{https://doi.org/\discretionary{}{}{}\begingroup
  \urlstyle{rm}\Url}\fi
\providecommand{\eprint}[2][]{\url{#2}}

\bibitem[{Andrychowicz et~al.(2023)Andrychowicz, Espeholt, Li, Merchant,
  Merose, Zyda, Agrawal,, and Kalchbrenner}]{andrychowicz2023deep}
Andrychowicz, M., L.~Espeholt, D.~Li, S.~Merchant, A.~Merose, F.~Zyda,
  S.~Agrawal, and N.~Kalchbrenner, 2023: Deep learning for day forecasts from
  sparse observations. \textit{arXiv preprint arXiv:2306.06079}.

\bibitem[{Battan(1973)}]{battan1973radar}
Battan, L.~J., 1973: \textit{Radar Observation of the Atmosphere}. Revised ed.,
  University of Chicago Press, Chicago, IL.

\bibitem[{Bras and Rodríguez-Iturbe(1993)Bras, and
  Rodríguez-Iturbe}]{Bras1993}
Bras, R.~L., and I.~Rodríguez-Iturbe, 1993: \textit{Random functions and
  hydrology}. Dover Publications, 559 pp.

\bibitem[{Cho and Kurdzo(2020)Cho, and Kurdzo}]{Cho2020}
Cho, J. Y.~N., and J.~M. Kurdzo, 2020: Weather radar network benefit model for
  flash flood casualty reduction. \textit{Journal of Applied Meteorology and
  Climatology}, \textbf{59~(4)}, 589--604, \doi{10.1175/JAMC-D-19-0176.1}.

\bibitem[{Ciach(2003)}]{Ciach2003}
Ciach, G.~J., 2003: Local random errors in tipping-bucket rain gauge
  measurements. \textit{Journal of Atmospheric and Oceanic Technology},
  \textbf{20~(5)}, 752–759,
  \doi{10.1175/1520-0426(2003)20<752:lreitb>2.0.co;2}.

\bibitem[{Ciach and Gebremichael(2020)Ciach, and Gebremichael}]{Ciach2020}
Ciach, G.~J., and M.~Gebremichael, 2020: Empirical distribution of conditional
  errors in radar rainfall products. \textit{Geophysical Research Letters},
  \textbf{47~(22)}, e2020GL090237, \doi{10.1029/2020gl090237}.

\bibitem[{Ciach and Krajewski(1999{\natexlab{a}})Ciach, and
  Krajewski}]{Ciach1999}
Ciach, G.~J., and W.~F. Krajewski, 1999{\natexlab{a}}: On the estimation of
  radar rainfall error variance. \textit{Advances in Water Resources},
  \textbf{22~(6)}, 585--595, \doi{10.1016/S0309-1708(98)00043-8}.

\bibitem[{Ciach and Krajewski(1999{\natexlab{b}})Ciach, and
  Krajewski}]{Ciach1999b}
Ciach, G.~J., and W.~F. Krajewski, 1999{\natexlab{b}}: Radar-rain gauge
  comparisons under observational uncertainties. \textit{Journal of Applied
  Meteorology}, \textbf{38~(10)}, 1519--1525,
  \doi{10.1175/1520-0450(1999)038<1519:RRGCUO>2.0.CO;2}.

\bibitem[{Ciach et~al.(2007)Ciach, Krajewski,, and Villarini}]{Ciach2007}
Ciach, G.~J., W.~F. Krajewski, and G.~Villarini, 2007: Product-error-driven
  uncertainty model for probabilistic quantitative precipitation estimation
  with {NEXRAD} data. \textit{Journal of Hydrometeorology}, \textbf{8~(6)},
  1325–1347, \doi{10.1175/2007jhm814.1}.

\bibitem[{Ciach et~al.(2000)Ciach, Morrissey,, and Krajewski}]{Ciach2000}
Ciach, G.~J., M.~L. Morrissey, and W.~F. Krajewski, 2000: Conditional bias in
  radar rainfall estimation. \textit{Journal of Applied Meteorology},
  \textbf{39~(11)}, 1941–1946,
  \doi{10.1175/1520-0450(2000)039<1941:cbirre>2.0.co;2}.

\bibitem[{Cocks et~al.(2016)Cocks, Martinaitis, Kaney, Zhang,, and
  Howard}]{Cocks2016}
Cocks, S.~B., S.~M. Martinaitis, B.~Kaney, J.~Zhang, and K.~Howard, 2016: {MRMS
  QPE} performance during the 2013/14 cool season. \textit{Journal of
  Hydrometeorology}, \textbf{17}, 791--810, \doi{10.1175/JHM-D-15-0095.1}.

\bibitem[{Cocks et~al.(2017)Cocks, Zhang, Martinaitis, Qi, Kaney,, and
  Howard}]{Cocks2017}
Cocks, S.~B., J.~Zhang, S.~M. Martinaitis, Y.~Qi, B.~Kaney, and K.~Howard,
  2017: {MRMS QPE} performance east of the {Rockies} during the 2014 warm
  season. \textit{Journal of Hydrometeorology}, \textbf{18}, 761--775,
  \doi{10.1175/JHM-D-16-0179.1}.

\bibitem[{Crum and Alberty(1993)Crum, and Alberty}]{Crum1993}
Crum, T.~D., and R.~L. Alberty, 1993: The {WSR-88D} and the {WSR-88D
  Operational Support Facility}. \textit{Bulletin of the American
  Meteorological Society}, \textbf{74~(9)}, 1669--1687,
  \doi{10.1175/1520-0477(1993)074<1669:TWATWO>2.0.CO;2}.

\bibitem[{Doviak and Zrnić(1984)Doviak, and Zrnić}]{Doviak1984}
Doviak, R.~J., and D.~S. Zrnić, 1984: \textit{Doppler Radar and Weather
  Observations}. Elsevier, \doi{10.1016/B978-0-12-221420-2.X5001-7}.

\bibitem[{Dowell et~al.(2022)}]{Dowell2022}
Dowell, D.~C., and Coauthors, 2022: The {High-Resolution Rapid Refresh (HRRR)}:
  An hourly updating convection-allowing forecast model. {Part I}: Motivation
  and system description. \textit{Weather and Forecasting}, \textbf{37~(8)},
  1371--1395, \doi{10.1175/WAF-D-21-0151.1}.

\bibitem[{Eldardiry et~al.(2015)Eldardiry, Habib,, and Zhang}]{Eldardiry2015}
Eldardiry, H., E.~Habib, and Y.~Zhang, 2015: On the use of radar-based
  quantitative precipitation estimates for precipitation frequency analysis.
  \textit{Journal of Hydrology}, \textbf{531}, 441--453,
  \doi{10.1016/j.jhydrol.2015.05.016}.

\bibitem[{Elfwing et~al.(2018)Elfwing, Uchibe,, and Doya}]{Elfwing2017}
Elfwing, S., E.~Uchibe, and K.~Doya, 2018: Sigmoid-weighted linear units for
  neural network function approximation in reinforcement learning.
  \textit{Neural Networks}, \textbf{107}, 3--11,
  \doi{10.1016/j.neunet.2017.12.012}.

\bibitem[{Epanechnikov(1969)}]{Epanechnikov1969}
Epanechnikov, V.~A., 1969: Non-parametric estimation of a multivariate
  probability density. \textit{Theory of Probability \& Its Applications},
  \textbf{14}, 153--158, \doi{10.1137/1114019}.

\bibitem[{Espeholt et~al.(2022)}]{espeholt2022deep}
Espeholt, L., and Coauthors, 2022: Deep learning for twelve hour precipitation
  forecasts. \textit{Nature Communications}, \textbf{13~(1)}, 5145,
  \doi{10.1038/s41467-022-32483-x}.

\bibitem[{Germann et~al.(2009)Germann, Berenguer, Sempere‐Torres,, and
  Zappa}]{Germann2009}
Germann, U., M.~Berenguer, D.~Sempere‐Torres, and M.~Zappa, 2009:
  {REAL—Ensemble} radar precipitation estimation for hydrology in a
  mountainous region. \textit{Quarterly Journal of the Royal Meteorological
  Society}, \textbf{135}, 445--456, \doi{10.1002/qj.375}.

\bibitem[{Glitto and Choy(1997)Glitto, and Choy}]{Glitto1997}
Glitto, P., and B.~Choy, 1997: A comparison of {WSR-88D} storm total
  precipitation performance during two tropical systems following changes to
  the multiplicative bias and upper reflectivity threshold. \textit{Weather and
  Forecasting}, \textbf{12~(3)}, 459--471,
  \doi{10.1175/1520-0434(1997)012<0459:ACOWST>2.0.CO;2}.

\bibitem[{Gneiting and Raftery(2007)Gneiting, and Raftery}]{Gneiting2007}
Gneiting, T., and A.~E. Raftery, 2007: Strictly proper scoring rules,
  prediction, and estimation. \textit{Journal of the American Statistical
  Association}, \textbf{102~(477)}, 359--378, \doi{10.1198/016214506000001437}.

\bibitem[{Goodfellow et~al.(2016)Goodfellow, Bengio,, and
  Courville}]{Goodfellow2016}
Goodfellow, I., Y.~Bengio, and A.~Courville, 2016: \textit{Deep learning}. The
  MIT Press.

\bibitem[{Gourley et~al.(2017)}]{Gourley2017}
Gourley, J.~J., and Coauthors, 2017: The {FLASH} project: Improving the tools
  for flash flood monitoring and prediction across the {United States}.
  \textit{Bulletin of the American Meteorological Society}, \textbf{98},
  361--372, \doi{10.1175/BAMS-D-15-00247.1}.

\bibitem[{Grams et~al.(2014)Grams, Zhang,, and Elmore}]{Grams2014}
Grams, H.~M., J.~Zhang, and K.~L. Elmore, 2014: Automated identification of
  enhanced rainfall rates using the near-storm environment for radar
  precipitation estimates. \textit{Journal of Hydrometeorology},
  \textbf{15~(3)}, 1238–1254, \doi{10.1175/jhm-d-13-042.1}.

\bibitem[{Habib et~al.(2004)Habib, Ciach,, and Krajewski}]{Habib2004}
Habib, E., G.~J. Ciach, and W.~F. Krajewski, 2004: A method for filtering out
  raingauge representativeness errors from the verification distributions of
  radar and raingauge rainfall. \textit{Advances in Water Resources},
  \textbf{27~(10)}, 967–980, \doi{10.1016/j.advwatres.2004.08.003}.

\bibitem[{Hanft et~al.(2023)Hanft, Zhang,, and Simpson}]{hanft2023}
Hanft, W., J.~Zhang, and M.~Simpson, 2023: Dual-pol {VPR} corrections for
  improved operational radar {QPE} in {MRMS}. \textit{Journal of
  Hydrometeorology}, \textbf{24~(3)}, 353 -- 371,
  \doi{10.1175/JHM-D-22-0010.1}.

\bibitem[{Harris and Chen(2025)Harris, and Chen}]{harris2025}
Harris, L., and T.~Chen, 2025: A space-time transformer for precipitation
  nowcasting. arXiv, \urlprefix\url{https://arxiv.org/abs/2511.11090},
  \doi{10.48550/ARXIV.2511.11090}.

\bibitem[{He et~al.(2011)He, Refsgaard, Sonnenborg, Vejen,, and
  Jensen}]{He2011}
He, X., J.~C. Refsgaard, T.~O. Sonnenborg, F.~Vejen, and K.~H. Jensen, 2011:
  Statistical analysis of the impact of radar rainfall uncertainties on water
  resources modeling. \textit{Water Resources Research}, \textbf{47}, W09526,
  \doi{10.1029/2011WR010670}.

\bibitem[{Heymsfield et~al.(2020)Heymsfield, Schmitt, Chen, Bansemer,
  Gettelman, Field,, and Liu}]{Heymsfield2020}
Heymsfield, A.~J., C.~Schmitt, C.-C.-J. Chen, A.~Bansemer, A.~Gettelman, P.~R.
  Field, and C.~Liu, 2020: Contributions of the liquid and ice phases to global
  surface precipitation: Observations and global climate modeling.
  \textit{Journal of the Atmospheric Sciences}, \textbf{77~(8)}, 2629--2648,
  \doi{10.1175/JAS-D-19-0352.1}.

\bibitem[{{Iowa Environmental Mesonet}(2026)}]{IEM2026}
{Iowa Environmental Mesonet}, 2026: {ASOS} and {HADS} precipitation archives.
  \urlprefix\url{https://mesonet.agron.iastate.edu/}, Iowa State University.

\bibitem[{Kirstetter et~al.(2015)Kirstetter, Gourley, Hong, Zhang,
  Moazamigoodarzi, Langston,, and Arthur}]{Kirstetter2015}
Kirstetter, P., J.~J. Gourley, Y.~Hong, J.~Zhang, S.~Moazamigoodarzi,
  C.~Langston, and A.~Arthur, 2015: Probabilistic precipitation rate estimates
  with ground‐based radar networks. \textit{Water Resources Research},
  \textbf{51~(3)}, 1422–1442, \doi{10.1002/2014wr015672}.

\bibitem[{Kitchen and Blackall(1992)Kitchen, and Blackall}]{Kitchen1992}
Kitchen, M., and R.~Blackall, 1992: Representativeness errors in comparisons
  between radar and gauge measurements of rainfall. \textit{Journal of
  Hydrology}, \textbf{134}, 13--33, \doi{10.1016/0022-1694(92)90026-R}.

\bibitem[{Krajewski et~al.(2011)Krajewski, Vignal, Seo,, and
  Villarini}]{Krajewski2011}
Krajewski, W.~F., B.~Vignal, B.-C. Seo, and G.~Villarini, 2011: Statistical
  model of the range-dependent error in radar-rainfall estimates due to the
  vertical profile of reflectivity. \textit{Journal of Hydrology},
  \textbf{402~(3–4)}, 306–316, \doi{10.1016/j.jhydrol.2011.03.024}.

\bibitem[{Krajewski et~al.(2010)Krajewski, Villarini,, and
  Smith}]{Krajewski2010}
Krajewski, W.~F., G.~Villarini, and J.~A. Smith, 2010: Radar-rainfall
  uncertainties: Where are we after thirty years of effort? \textit{Bulletin of
  the American Meteorological Society}, \textbf{91~(1)}, 87–94,
  \doi{10.1175/2009bams2747.1}.

\bibitem[{LeCun et~al.(1998)LeCun, Bottou, Bengio,, and Haffner}]{LeCun1998}
LeCun, Y., L.~Bottou, Y.~Bengio, and P.~Haffner, 1998: Gradient-based learning
  applied to document recognition. \textit{Proceedings of the IEEE},
  \textbf{86~(11)}, 2278--2324, \doi{10.1109/5.726791}.

\bibitem[{Lee(2006)}]{Lee2006}
Lee, G.~W., 2006: Sources of errors in rainfall measurements by polarimetric
  radar: Variability of drop size distributions, observational noise, and
  variation of relationships between {R} and polarimetric parameters.
  \textit{Journal of Atmospheric and Oceanic Technology}, \textbf{23},
  1005--1028, \doi{10.1175/JTECH1899.1}.

\bibitem[{Lundberg and Lee(2017)Lundberg, and Lee}]{Lundberg2017}
Lundberg, S.~M., and S.-I. Lee, 2017: A unified approach to interpreting model
  predictions. \textit{Advances in Neural Information Processing Systems},
  Curran Associates, Inc., Vol.~30, 4765--4774.

\bibitem[{Maddox et~al.(2002)Maddox, Zhang, Gourley,, and Howard}]{Maddox2002}
Maddox, R.~A., J.~Zhang, J.~J. Gourley, and K.~W. Howard, 2002: Weather radar
  coverage over the contiguous {United States}. \textit{Weather and
  Forecasting}, \textbf{17~(4)}, 927--934,
  \doi{10.1175/1520-0434(2002)017<0927:WRCOTC>2.0.CO;2}.

\bibitem[{Martinaitis et~al.(2018)Martinaitis, Grams, Langston, Zhang,, and
  Howard}]{Martinaitis2018}
Martinaitis, S.~M., H.~M. Grams, C.~Langston, J.~Zhang, and K.~Howard, 2018: A
  real-time evaporation correction scheme for radar-derived mosaicked
  precipitation estimations. \textit{Journal of Hydrometeorology},
  \textbf{19~(1)}, 87–111, \doi{10.1175/jhm-d-17-0093.1}.

\bibitem[{Martinaitis et~al.(2020)}]{Martinaitis2020}
Martinaitis, S.~M., and Coauthors, 2020: A physically based multisensor
  quantitative precipitation estimation approach for gap-filling radar
  coverage. \textit{Journal of Hydrometeorology}, \textbf{21~(7)}, 1485–1511,
  \doi{10.1175/jhm-d-19-0264.1}.

\bibitem[{Menne et~al.(2023)}]{Menne2023GHCNh}
Menne, M.~J., and Coauthors, 2023: {Global Historical Climatology
  Network-Hourly (GHCNh)}, version 1. NOAA National Centers for Environmental
  Information, \doi{10.25921/jp3d-3v19}.

\bibitem[{Murphy(2012)}]{Murphy2012}
Murphy, K.~P., 2012: \textit{Machine learning : a probabilistic perspective}.
  MIT Press.

\bibitem[{{NOAA National Centers for Environmental
  Information}(2026)}]{NCEI2026HOMR}
{NOAA National Centers for Environmental Information}, 2026: {Historical
  Observing Metadata Repository (HOMR)}.
  \urlprefix\url{https://www.ncei.noaa.gov/access/homr/}.

\bibitem[{Ochoa-Rodriguez et~al.(2019)Ochoa-Rodriguez, Wang, Willems,, and
  Onof}]{Ochoa-Rodriguez2019-kx}
Ochoa-Rodriguez, S., L.-P. Wang, P.~Willems, and C.~Onof, 2019: A review of
  radar‐rain gauge data merging methods and their potential for urban
  hydrological applications. \textit{Water Resour. Res.}, \textbf{55~(8)},
  6356--6391, \doi{10.1029/2018WR023332}.

\bibitem[{Osborne et~al.(2026)Osborne, Zhang, Clark,, and Howard}]{Osborne2026}
Osborne, A.~P., J.~Zhang, R.~A. Clark, and K.~W. Howard, 2026: Optimization of
  a machine learning {Multi-Radar Multi-Sensor (MRMS)} precipitation estimation
  approach over the western {United States}. \textit{Artificial Intelligence
  for the Earth Systems}, \textbf{5~(2)}, e240013,
  \doi{10.1175/aies-d-24-0013.1}.

\bibitem[{Osborne et~al.(2023)Osborne, Zhang, Simpson, Howard,, and
  Cocks}]{Osborne2023}
Osborne, A.~P., J.~Zhang, M.~J. Simpson, K.~W. Howard, and S.~B. Cocks, 2023:
  Application of machine learning techniques to improve {Multi-Radar
  Multi-Sensor (MRMS)} precipitation estimates in the western {United States}.
  \textit{Artificial Intelligence for the Earth Systems}, \textbf{2~(2)},
  e220053, \doi{10.1175/aies-d-22-0053.1}.

\bibitem[{Rigby and Stasinopoulos(2005)Rigby, and Stasinopoulos}]{Rigby2005}
Rigby, R.~A., and D.~M. Stasinopoulos, 2005: Generalized additive models for
  location, scale and shape. \textit{Journal of the Royal Statistical Society
  Series C: Applied Statistics}, \textbf{54}, 507--554,
  \doi{10.1111/j.1467-9876.2005.00510.x}.

\bibitem[{Rossa et~al.(2010)}]{Rossa2010}
Rossa, A., and Coauthors, 2010: Propagation of uncertainty from observing
  systems into {NWP}: {COST‐731 Working Group 1}. \textit{Atmospheric Science
  Letters}, \textbf{11}, 145--152, \doi{10.1002/asl.274}.

\bibitem[{Ryzhkov et~al.(2014)Ryzhkov, Diederich, Zhang,, and
  Simmer}]{Ryzhkov2014}
Ryzhkov, A., M.~Diederich, P.~Zhang, and C.~Simmer, 2014: Potential utilization
  of specific attenuation for rainfall estimation, mitigation of partial beam
  blockage, and radar networking. \textit{Journal of Atmospheric and Oceanic
  Technology}, \textbf{31~(3)}, 599–619, \doi{10.1175/jtech-d-13-00038.1}.

\bibitem[{Ryzhkov et~al.(2022)Ryzhkov, Zhang, Bukov\v{c}i\'{c}, Zhang,, and
  Cocks}]{Ryzhkov2022}
Ryzhkov, A., P.~Zhang, P.~Bukov\v{c}i\'{c}, J.~Zhang, and S.~Cocks, 2022:
  Polarimetric radar quantitative precipitation estimation. \textit{Remote
  Sensing}, \textbf{14~(7)}, 1695, \doi{10.3390/rs14071695}.

\bibitem[{Ryzhkov and Zrni\'{c}(1995)Ryzhkov, and Zrni\'{c}}]{Ryzhkov1995}
Ryzhkov, A.~V., and D.~S. Zrni\'{c}, 1995: Comparison of dual-polarization
  radar estimators of rain. \textit{Journal of Atmospheric and Oceanic
  Technology}, \textbf{12~(2)}, 249--256,
  \doi{10.1175/1520-0426(1995)012<0249:CODPRE>2.0.CO;2}.

\bibitem[{S{\o}nderby et~al.(2020)}]{sonderby2020metnet}
S{\o}nderby, C.~K., and Coauthors, 2020: {MetNet}: A neural weather model for
  precipitation forecasting. \textit{arXiv preprint arXiv:2003.12140}.

\bibitem[{Srivastava et~al.(2014)Srivastava, Hinton, Krizhevsky, Sutskever,,
  and Salakhutdinov}]{Srivastava2014}
Srivastava, N., G.~Hinton, A.~Krizhevsky, I.~Sutskever, and R.~Salakhutdinov,
  2014: Dropout: A simple way to prevent neural networks from overfitting.
  \textit{Journal of Machine Learning Research}, \textbf{15~(56)}, 1929--1958.

\bibitem[{Villarini and Krajewski(2009)Villarini, and
  Krajewski}]{Villarini2009-ii}
Villarini, G., and W.~F. Krajewski, 2009: Empirically based modelling of
  radar‐rainfall uncertainties for a {C}‐band radar at different
  time‐scales. \textit{Quarterly Journal of the Royal Meteorological
  Society}, \textbf{135}, 1424--1438, \doi{10.1002/qj.454}.

\bibitem[{Villarini and Krajewski(2010)Villarini, and
  Krajewski}]{Villarini2010}
Villarini, G., and W.~F. Krajewski, 2010: Review of the different sources of
  uncertainty in single polarization radar-based estimates of rainfall.
  \textit{Surveys in Geophysics}, \textbf{31~(1)}, 107--129,
  \doi{10.1007/s10712-009-9079-x}.

\bibitem[{Villarini et~al.(2008)Villarini, Mandapaka, Krajewski,, and
  Moore}]{Villarini2008}
Villarini, G., P.~V. Mandapaka, W.~F. Krajewski, and R.~J. Moore, 2008:
  Rainfall and sampling uncertainties: A rain gauge perspective.
  \textit{Journal of Geophysical Research Atmospheres}, \textbf{113}, D11102,
  \doi{10.1029/2007JD009214}.

\bibitem[{Villarini et~al.(2014)Villarini, Seo, Serinaldi,, and
  Krajewski}]{Villarini2014}
Villarini, G., B.-C. Seo, F.~Serinaldi, and W.~F. Krajewski, 2014: Spatial and
  temporal modeling of radar rainfall uncertainties. \textit{Atmospheric
  Research}, \textbf{135-136}, 91–101, \doi{10.1016/j.atmosres.2013.09.007}.

\bibitem[{White and Nelson(2024)White, and Nelson}]{White2024}
White, P., and P.~A. Nelson, 2024: Evaluation of sub‐hourly {MRMS}
  quantitative precipitation estimates in mountainous terrain using machine
  learning. \textit{Water Resources Research}, \textbf{60~(12)}, e2024WR037437,
  \doi{10.1029/2024wr037437}.

\bibitem[{Wilson et~al.(2020)Wilson, Megenhardt,, and Pinto}]{Wilson2020}
Wilson, J., D.~Megenhardt, and J.~Pinto, 2020: {NWP} and radar extrapolation:
  Comparisons and explanation of errors. \textit{Monthly Weather Review},
  \textbf{148~(12)}, 4783--4798, \doi{10.1175/MWR-D-20-0221.1}.

\bibitem[{Wilson and Brandes(1979)Wilson, and Brandes}]{brandes1979radar}
Wilson, J.~W., and E.~A. Brandes, 1979: Radar measurement of rainfall---a
  summary. \textit{Bulletin of the American Meteorological Society},
  \textbf{60~(9)}, 1048--1058,
  \doi{10.1175/1520-0477(1979)060<1048:RMORS>2.0.CO;2}.

\bibitem[{{World Meteorological Organization}(2024)}]{WMO2024Vol1}
{World Meteorological Organization}, 2024: \textit{Guide to Instruments and
  Methods of Observation: Measurement of Meteorological Variables}, Vol.~I.
  World Meteorological Organization, Geneva, Switzerland,
  \urlprefix\url{https://library.wmo.int/idurl/4/68695}, {WMO-No.~8}.

\bibitem[{Zawadzki(1982)}]{Zawadzki1982}
Zawadzki, I., 1982: The quantitative interpretation of weather radar
  measurements. \textit{Atmosphere-Ocean}, \textbf{20~(2)}, 158–180,
  \doi{10.1080/07055900.1982.9649137}.

\bibitem[{Zhang and Qi(2010)Zhang, and Qi}]{Zhang2010}
Zhang, J., and Y.~Qi, 2010: A real-time algorithm for the correction of
  brightband effects in radar-derived {QPE}. \textit{Journal of
  Hydrometeorology}, \textbf{11~(5)}, 1157--1171, \doi{10.1175/2010JHM1201.1}.

\bibitem[{Zhang et~al.(2020)Zhang, Tang, Cocks, Zhang, Ryzhkov, Howard,
  Langston,, and Kaney}]{Zhang2020}
Zhang, J., L.~Tang, S.~Cocks, P.~Zhang, A.~Ryzhkov, K.~Howard, C.~Langston, and
  B.~Kaney, 2020: A dual-polarization radar synthetic {QPE} for operations.
  \textit{Journal of Hydrometeorology}, \textbf{21~(11)}, 2507–2521,
  \doi{10.1175/jhm-d-19-0194.1}.

\bibitem[{Zhang et~al.(2011)}]{Zhang2011}
Zhang, J., and Coauthors, 2011: {National Mosaic and Multi-Sensor QPE (NMQ)}
  system: Description, results, and future plans. \textit{Bulletin of the
  American Meteorological Society}, \textbf{92}, 1321--1338,
  \doi{10.1175/2011BAMS-D-11-00047.1}.

\bibitem[{Zhang et~al.(2016)}]{Zhang2016}
Zhang, J., and Coauthors, 2016: {Multi-Radar Multi-Sensor (MRMS)} quantitative
  precipitation estimation: Initial operating capabilities. \textit{Bulletin of
  the American Meteorological Society}, \textbf{97~(4)}, 621–638,
  \doi{10.1175/bams-d-14-00174.1}.

\end{thebibliography}

\end{document}